\documentclass{article} %
\usepackage{iclr2027_conference,times}

\usepackage{amsmath,amsfonts,bm}

\def\eqref#1{equation~\ref{#1}}

\def\1{\bm{1}}

\DeclareMathAlphabet{\mathsfit}{\encodingdefault}{\sfdefault}{m}{sl}
\SetMathAlphabet{\mathsfit}{bold}{\encodingdefault}{\sfdefault}{bx}{n}

\newcommand{\R}{\mathbb{R}}

\usepackage{hyperref}
\usepackage{url}

\usepackage{graphicx}
\usepackage{longtable}
\usepackage{booktabs}
\usepackage{array}
\usepackage[table]{xcolor}
\usepackage{caption}
\usepackage{booktabs}
\usepackage{tabularx}
\usepackage{graphicx}
\usepackage{framed}
\usepackage{fvextra}
\usepackage{amssymb}   %
\usepackage{tikz}      %
\usepackage{array}     %
\usepackage{booktabs}  %

\title{ANIMACT: What Breaks When Characters Meet? A Capability Taxonomy for Multi-Reference Animated Video Generation
}

\author{
\begin{tabular}{@{}l@{}}
\textbf{Shweta Bhardwaj$^{1,2}$}\thanks{Work conducted during an internship at Deccan AI.}
\hspace{0.5em} \textbf{Ankit Khedia$^{2}$}
\hspace{0.5em} \textbf{Rachana Yalla$^{2}$}
\hspace{0.5em} \textbf{Navaneeth Bodla$^{2}$}
\\[4pt]
\textbf{Tianyi Zhou$^{3,+}$}
\hspace{0.5em} \textbf{Tom Goldstein$^{1,+}$}
\end{tabular}
\\[12pt]
$^{1}$University of Maryland, College Park
\qquad
$^{2}$Deccan AI \\
$^{3}$Mohamed bin Zayed University of Artificial Intelligence (MBZUAI) \\
\texttt{shweta12@umd.edu} (Corresponding author)
}

\iclrfinalcopy %
\begin{document}

\maketitle
\begingroup
\renewcommand{\thefootnote}{+}
\footnotetext{Joint senior authorship and research supervision.}
\endgroup

\begin{abstract}
Reference-conditioned animated video generation requires models to preserve
visually specified characters and props while executing a short story with
the correct actions, interactions, and bindings. Animation makes this
evaluation particularly challenging: stylized deformation and exaggerated
motion may be intentional, while identity, contact, weight, and
who-acted-on-whom must remain visually clear. Existing benchmarks capture
parts of this problem, but do not jointly evaluate reference-grounded story
execution within a single generated clip. We introduce \textbf{ANIMACT}, a human evaluation benchmark that
combines 14 overall criteria with eight targeted capability probes, covering
reference fidelity, action execution, role assignment, interaction,
identity preservation, and temporal, spatial, and physical stability. The
benchmark contains 317 human-verified stories spanning 64 characters and
13 props; 95\% are multi-character, and each conditions on 1--4 reference
assets together with evaluation-only visual and action annotations. Across
1,902 clips from six reference-to-video systems, Seedance-2.5 is the clear
overall leader, yet substantial failures remain: $40\%$ of scripted
character-to-character interaction edges do not occur, appearance
consistency degrades as reference load increases while entity presence
remains stable, and only $6.4\%$ of clips pass all applicable evaluation
axes. Finally, we show that AI judges recover aggregate model trends much
better than individual human judgments, making them useful for relative
model comparisons but not yet a replacement for fine-grained human
evaluation.

\end{abstract}

\section{Introduction}
\label{sec:introduction}

Recent advances in video generation have pushed the field beyond producing short, visually plausible clips \cite{ho2022video, girdhar2024emuvideo, chen2024videocrafter2} toward coherent narratives with persistent characters and increasingly plausible motion, as seen in OpenAI's Sora \cite{openai2024sora}, Google's Veo 3 \cite{veo2025}, Kuaishou's Kling \cite{klingo2025}, Alibaba's Wan \cite{wan2025}, Tencent's HunyuanVideo \cite{hunyanvideo2025}, and ByteDance's Seedance in \cite{gao2025seedance}.
This progress is
particularly relevant to animation, which spans film and television, games,
advertising, and educational media, yet has received substantially less
attention than natural-video generation. Recent animation-specific efforts
such as AniSora \cite{jiang2025anisora} and AnimationBench
\cite{wu2026animationbench} highlight this gap: models and evaluation
protocols developed primarily for natural or realistic video do not
necessarily capture the stylized appearance, exaggerated motion, and
character consistency required by animation. Reference-conditioned video is especially relevant in this setting, where
creators work with fixed characters and props rather than unconstrained text
prompts. In such settings, however, knowing which model looks best on
average is not enough.
Different shots demand different capabilities: a close-up requires appearance fidelity, an action sequence requires identity to survive motion, a hand-off requires correct character--prop binding, and a multi-beat scene requires the intended events to occur in order. Practitioners therefore need a capability profile that reveals not only which models perform well, but \emph{what they can be trusted to do} and where failures remain likely.

This requires evaluating more than reference fidelity. Given specific characters and props fixed by reference images, a model must preserve who appears and how they look, execute the requested actions with the correct participants, and maintain coherent motion, contact, objects, and scene geometry throughout the clip. These requirements are tightly coupled: a model may preserve every character but omit an action, complete the action with the wrong look-alike, or follow the story while introducing unstable objects or physically implausible interactions. In animation, this
evaluation is further complicated by the fact that deformation,
exaggeration, and departures from real-world motion may be intentional,
while contact, weight, object binding, and who-acted-on-whom must still
remain visually clear and physically sensible under the logic of the scene
and the principles of animation
\cite{thomas1981illusion,jiang2025anisora,wu2026animationbench}. The
challenge is therefore not simply whether individual capabilities work in
isolation, but whether they hold together while the model executes a story.

Existing evaluations capture important pieces of this problem, but not
their conjunction. General-purpose suites measure visual quality, temporal
consistency, and text alignment
\cite{huang2024vbench,huang2025vbenchpp,zheng2025vbench2,Liu_2024_CVPR,
han2025videobench}. Benchmarks for compositionality \cite{Sun_2025_CVPR},
physical commonsense \cite{meng2024phygenbench,bansal2024videophy}, and
story completion \cite{wang2025storyeval} probe actions and events, but
their entities are specified primarily through text and therefore do not
test whether the \emph{correct referenced characters} perform them.
Reference-conditioned benchmarks instead emphasize subject fidelity
\cite{yuan2026opensvnexus}, character-referenced image sequences
\cite{zhuang2026vistorybench}, or multi-element conditioning
\cite{fei2025skyreels}. Animation-specific evaluation has also begun to
emerge: AniSora evaluates visual quality, motion, image--video consistency,
and character consistency \cite{jiang2025anisora}; AnimeReward studies
human preferences over anime appearance and temporal consistency
\cite{zhu2025animereward}; and, more recently, AnimationBench evaluates
character-centric image-to-video generation through animation principles,
IP preservation, and broader video quality \cite{wu2026animationbench}.
Multi-shot benchmarks follow characters across cuts
\cite{wu2025moviebench,shi2026msvbench,he2026entitybench}, but distribute
the narrative over separately generated shots, while multi-subject methods
report identity entanglement and degraded interactions as the cast grows
\cite{liao2025charactermixing,meng2026identitygrpo,deng2026magref},
typically on method-specific evaluations. What remains missing is a holistic
evaluation of \emph{reference-grounded story execution}: whether multiple
visually specified characters and props can preserve their identities while
carrying out the intended actions and interactions within the same generated
clip.

We introduce \textbf{ANIMACT (ANIMated-video Assessment by Capability Taxonomy)}, a holistic human evaluation study of multi-reference, story-driven animated video generation. Each task provides fixed visual references for its characters and props together with a short narrative, and asks a model to realize that story in a single generated clip. ANIMACT evaluates the resulting videos along two complementary views: broad criteria that characterize the quality and completeness of every generation, and targeted probes that isolate specific capabilities such as interaction, role assignment, identity preservation, and physical stability. This distinction lets us ask both \emph{which model performs better overall} and \emph{why a model succeeds or fails on a particular kind of production demand}. We rely on human judgments because many such failures require jointly tracking reference identity and temporal events; existing automated evaluators are generally validated on coarser dimensions or aggregate rankings \cite{wang2025storyeval,zhuang2026vistorybench,wu2026animationbench,shi2026msvbench}. To reduce subjective preference, evaluation is based on factual judgments about what appears and happens in the clip rather than generic visual appeal \cite{Liu_2024_CVPR,han2025videobench,zhang2026scivbench}.

Our evaluation of six reference-to-video systems reveals complementary
failures across capabilities. Seedance-2.5 ranks first among the evaluated
models on most criteria, yet strong aggregate performance rarely translates
into a fully correct clip. Models realize only $71.8\%$ of scripted actions
overall, and character-to-character interaction is particularly difficult:
$40\%$ of scripted interaction edges never occur. Increasing reference load
leaves entity presence largely intact while progressively degrading
appearance consistency. Failures also accumulate across otherwise strong
capabilities, and only $6.4\%$ of clips pass all applicable axes. These
results suggest that the central challenge is not mastering any single
aspect of reference-conditioned generation, but satisfying identity,
narrative, interaction, and physical constraints \emph{jointly}. Finally, we ask whether multimodal AI judges can replace human evaluation.
We find that they recover aggregate model comparisons reasonably well, but
do not reliably reproduce the individual human judgments needed for
fine-grained capability analysis. Thus, AI judges are useful for relative
model comparison, but human evaluation remains necessary for detailed
ANIMACT assessment.

Our main contributions are:
\begin{itemize}
\item We formulate \textbf{reference-grounded animated video generation} as a holistic evaluation problem and introduce \textbf{ANIMACT}, a human evaluation benchmark with two complementary families: \emph{overall rubric} that assess every clip for reference fidelity, action execution, and temporal, spatial, and physical stability, and \emph{targeted probes} that isolate specific capabilities such as interaction, role assignment, occlusion recovery, and identity preservation.

\item We construct a \textbf{human-verified corpus of 317 reference-grounded stories} spanning 64 characters and 13 props, with 95\% multi-character scenes. Each story pairs 1--4 reference assets with a generation prompt and \textit{evaluation-only annotations} of visual details and scripted key actions.

\item We evaluate six reference-to-video systems and find \textbf{Seedance-2.5 to be the clear overall leader across the evaluated suite}, while uncovering complementary failures in action completion, character interaction, reference fidelity, and physical stability; only $6.4\%$ of clips satisfy all applicable overall criteria.

\item We show that AI judges recover aggregate model trends substantially better than they reproduce human judgments on individual clips, supporting their use for relative model comparison but not as a replacement for fine-grained human evaluation. 
\end{itemize}

\begin{figure}[ht]
    \centering
    \includegraphics[
        width=0.9\linewidth,
        trim=2cm 0cm 3cm 0cm,
        clip
    ]{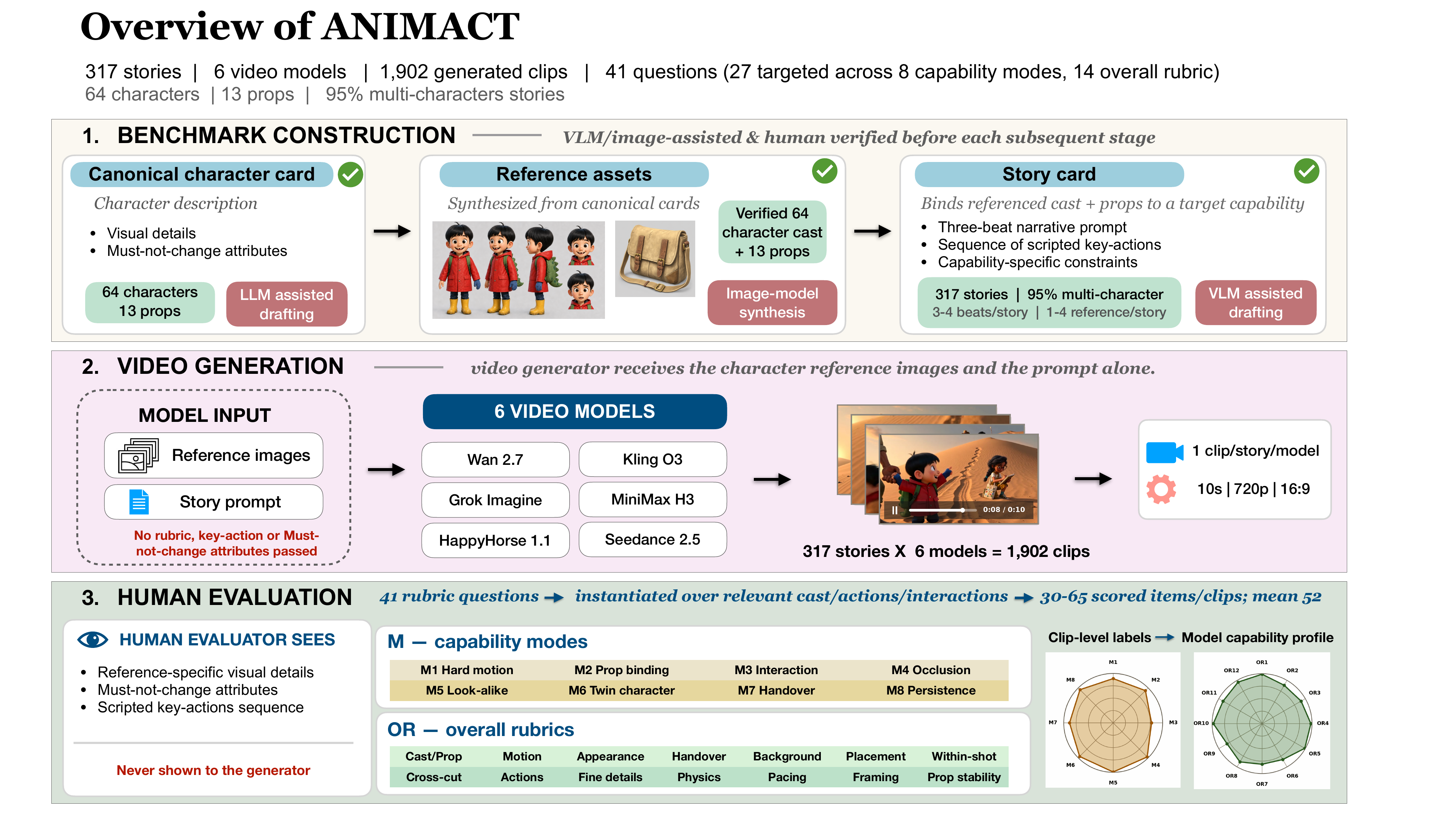}
\caption{\footnotesize{\textbf{Overview of ANIMACT.} ANIMACT comprises 317 stories spanning 64 characters and 13 props, each targeting one of eight capability modes (35--41 stories/mode). Six video-generation models produce 1,902 clips from reference images and story prompts alone; human evaluators additionally access hidden reference-specific constraints and scripted key actions. Evaluation uses 27 targeted questions across the eight modes and 14 overall rubric criteria to produce fine-grained clip- and model-level capability profiles.}}
    \label{fig:overview}
\end{figure}

\section{ANIMACT Corpus and Evaluation}
\label{sec:corpus}
ANIMACT (ANIMated-video Assessment by Capability Taxonomy) evaluates whether a reference-to-video model can realize a short, multi-character story from fixed visual references specifying the characters and any relevant props. Each task pairs one to four such references with a single narrative prompt constructed from 3--4 ordered story beats, each denoting a major action or event in the intended sequence. The \emph{story} is the unit of benchmark design, and the generated \emph{clip} is the unit of measurement. We organize the study in three stages: (i) benchmark construction, comprising verified reference assets, capability-targeted stories, and their evaluation criteria; (ii) video generation under a common protocol; and (iii)  human evaluation. The frozen benchmark contains 317 stories, yielding 1,902 clips across six video-generation models. We additionally study whether multimodal AI judges can reproduce the resulting human evaluations.

\subsection{Corpus Construction}
\label{subsec:assets}

\paragraph{Reference assets.}
We first construct a frozen bank of 64 characters and 13 props to control the visual identity of characters and props used across stories, as shown in Stage-1 in Fig.\ref{fig:overview}. For each character, Gemini 3.1-Pro \cite{google2026gemini31pro} is used to draft a canonical card, which we then manually refine to specify the character's visual appearance, distinguishing details, and \texttt{must\_not\_change} attributes. We generate character reference images from the canonical-card specifications and prop reference images from their visual descriptions using GPT-Image-2 \footnote{\url{https://developers.openai.com/api/docs/models/gpt-image-2}}. Three annotators independently verify character references against their canonical-card descriptors and check consistency across rendered views; prop references are similarly checked against their visual specifications. Images with baked-in backgrounds, cropped body parts, missing or mismatched details, or cross-view inconsistencies are revised based on annotator feedback and re-verified before entering the frozen benchmark. Further details on the verification protocol and agreement statistics are provided in Appendix~\ref{appsec:assets}.
\vspace{-0.3cm}
\paragraph{Capability-targeted story construction.}
Each story is constructed around one of eight ``M'' capability modes, covering difficult motion, character--prop binding, interaction, identity preservation under occlusion or visually similar casts, handovers, and temporal persistence, as shown in Fig. \ref{fig:overview}. The target capability is built into the narrative rather than assigned post hoc: for example, an occlusion story requires a character to disappear and re-emerge, while a handover story requires an object to physically change hands. We use GPT-5.5 \cite{openai2026gpt55} to draft the story cards, and use the same model during story card revision.
The modes are approximately balanced, with 35--41 stories per mode. Stories contain one to four characters and zero to two props, with at most four reference images per task; 95\% involve multiple characters. 
Each story also stores evaluation-only metadata---reference-specific visual details, \texttt{must\_not\_change} attributes, and scripted key actions---used solely for evaluation. Interaction-focused stories include an ordered interaction graph for grading contact events individually. Before generation, each story card is independently human-verified for capability alignment, prompt--asset consistency, and feasibility; flagged cards are revised and re-verified. Full mode definitions, story schema, verification protocol, and corpus distributions are provided in Appendix~\ref{appsec:stories}.
\vspace{-0.3cm}
\paragraph{Evaluation taxonomy.}
As summarized in Fig.~\ref{fig:overview}, we evaluate each clip with two
complementary question families: 27 targeted \textbf{M} questions, each
applied only to stories belonging to its corresponding capability mode, and
14 \textbf{OR} (\emph{overall rubric}) criteria, each applied to every clip
regardless of capability mode, covering reference fidelity, action execution,
and temporal, spatial, and physical stability.
The 41 rubric questions are instantiated over relevant characters, props, actions, and interactions, yielding 30--65 scored items per clip (52 on average). Questions are binary, ternary (\emph{Yes/Partial/No}), or checklist-based, with conditional items applied only when relevant; scores are normalized so that higher values indicate better performance. Appendix~\ref{appsec:eval-taxonomy} provide further details on the taxonomy and evaluation protocol.\\
\vspace{-0.2cm}
\subsection{Reference-to-Video Generation}
\label{subsec:generation}
We generate one clip per story with six reference-to-video models: Wan 2.7 (\cite{wan2025}), Kling O3\footnote{\url{https://app.klingai.com}}, Grok Imagine\footnote{\url{https://x.ai/news/grok-imagine-video-1-5}}, MiniMax-H3 (\cite{minimax2026h3}), Happy Horse 1.1\footnote{\url{https://fal.ai/models/alibaba/happy-horse/v1.1/reference-to-video}}, and Seedance 2.5 (\cite{seedance2_5}). Each model receives the same narrative prompt and frozen reference images under a common protocol targeting 10\,s, 16:9, and 720p, except Kling~O3, whose endpoint fixes the output at $3840\times2160$. All models receive the same style instruction, ``stylized 3D CGI, animated-film video.''. Differences are otherwise limited to vendor-imposed constraints such as reference caps and supported output settings. We disable prompt expansion where available and keep safety filters at their default settings; refusals and API errors are recorded rather than regenerated under altered settings. Wan~2.7 also receives a fixed negative prompt suppressing speech and lip-sync because it generates audio unconditionally. Full endpoint configurations and payloads are provided in Appendix~\ref{app:generation}.
\vspace{-0.2cm}
\subsection{Human Evaluation}
\label{subsec:human}
Human evaluation is organized by story: evaluators see the reference assets, narrative prompt, evaluation-only visual constraints, and scripted key actions, and score each of the six clips using the applicable M and OR questions. Evaluating all six models on the same story controls for differences in story difficulty. Model identity is hidden, and clip order is shuffled within each story. Each clip requires scoring 52 items on average and takes approximately 20--30 minutes to evaluate. Given this annotation burden, we use an annotate-then-review protocol rather than collecting three independent annotations per clip. Labels are collected from 13 annotators and checked by 9 reviewers
; accordingly, we do not estimate a human performance ceiling. Further details on the annotation pool and review protocol are provided in Appendix~\ref{appsec:human-annotation-protocol}.

\section{Main Findings}
\label{sec:findings}
We now report the human-evaluation results across the six models, beginning with overall performance under the OR criteria. We then use the targeted M probes to examine capability-specific failure patterns.

\begin{figure}[ht]
    \centering
    \includegraphics[width=0.75\linewidth]{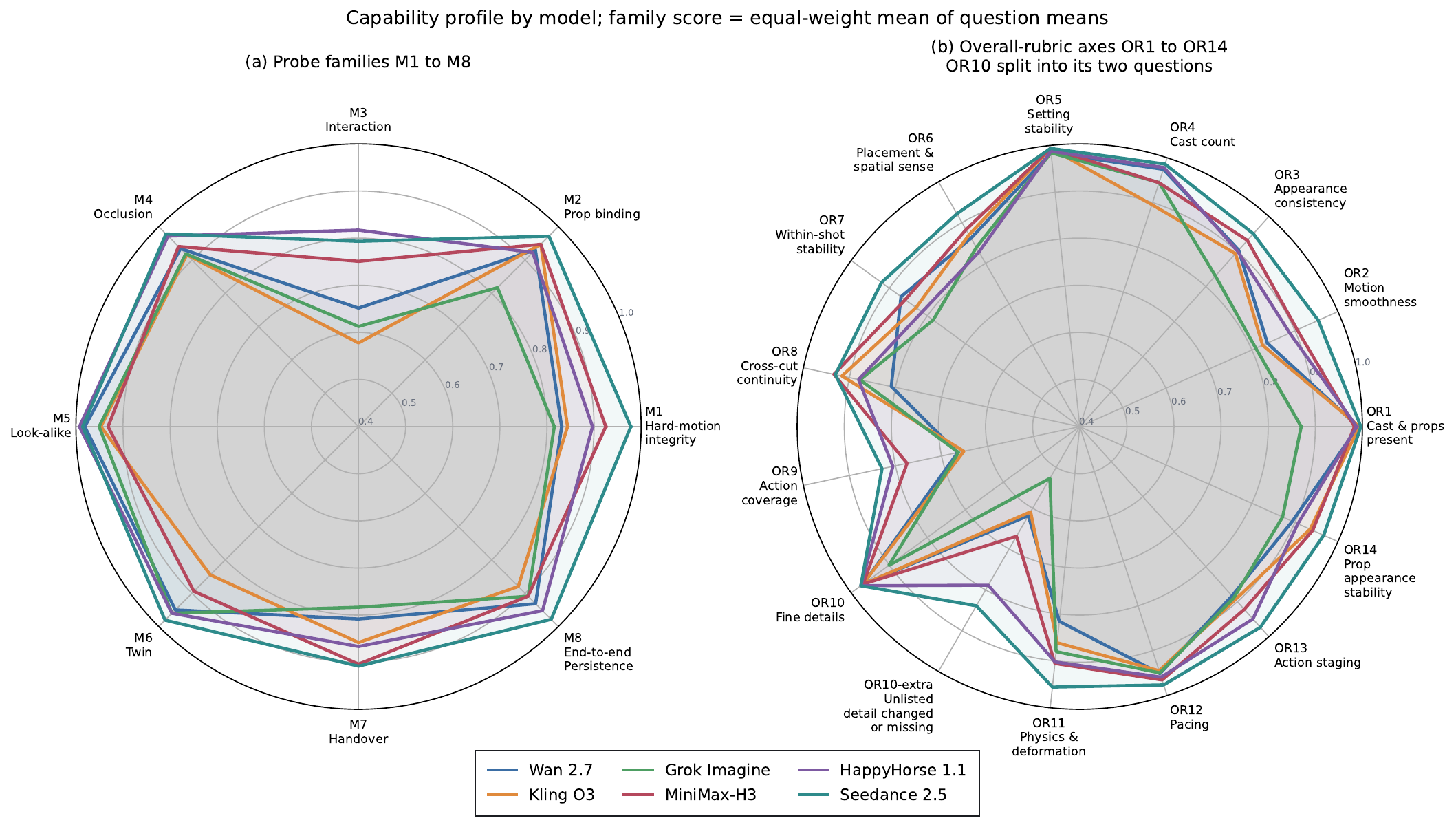}
    \caption{\footnotesize{\textbf{ANIMACT capability profile across models.}
A family or axis score is the equal-weight mean of its question means.
(a) The eight probe families M1--M8, each scored only on stories designed to test that capability.
(b) The fourteen overall-rubric axes, scored on every clip regardless of what its story was designed to test.}}

    \label{fig:fig1_radarplots}
\end{figure}
\vspace{-0.2cm}
\subsection{One clear Leader; Interaction is the wall}
\label{sec:leaderboard}
We summarize the performance profiles of all six models across the two evaluation families in Fig.~\ref{fig:fig1_radarplots}. On the overall criteria reported in Fig.~\ref{fig:fig1_radarplots}(b), Seedance-2.5 leads on 13 of the 15 reported OR scores, with the two OR10 components reported separately because they use different response formats. Across all 23 rubric rows, Seedance-2.5 leads on 19, while MiniMax-H3 and HappyHorse-1.1 each lead on two. By mean clip-level score over all $1{,}902$ clips, weighting every scored item equally, the ordering is Seedance-2.5 $>$ MiniMax-H3 $>$ HappyHorse-1.1 $>$ Wan-2.7 $>$ Kling-O3 $>$ Grok-Imagine. However, story-level bootstrapping with Holm correction does not reliably separate HappyHorse, Wan and Kling (Appendix Table~\ref{apptab:leaderboard-separation}).

Importantly, this ordering is not an artifact of aggregating questions into rubric families. At the individual-question level, Seedance-2.5 leads on 32 of 58 questions, and the models retain the same ordering by mean rank. The complete question-level results are given in Appendix Table~\ref{tab:per-question-m} and ~\ref{tab:per-question-or}. While the Fig.~\ref{figapp:score_distributions_profile} shows the within-family distributions underlying the aggregate scores, both in the Appendix. Despite these performance differences, Fig.~\ref{fig:fig1_radarplots}(a) reveals a shared weakness: interaction (M3) is the lowest-scoring probe family for all six models. We examine this failure next.

\begin{center}
\vspace{-0.1cm}
\fbox{%
\begin{minipage}{0.94\linewidth}
\textbf{Takeaway.} Seedance-2.5 leads overall and at the
question level, followed by MiniMax-H3, although several middle-ranked
models are not reliably separated.
\end{minipage}%
}
\vspace{-0.1cm}
\end{center}
\vspace{-0.2cm}
\subsection{Interaction is consistently under-produced}

\begin{figure}[ht]
    \centering
    \includegraphics[width=1\linewidth]{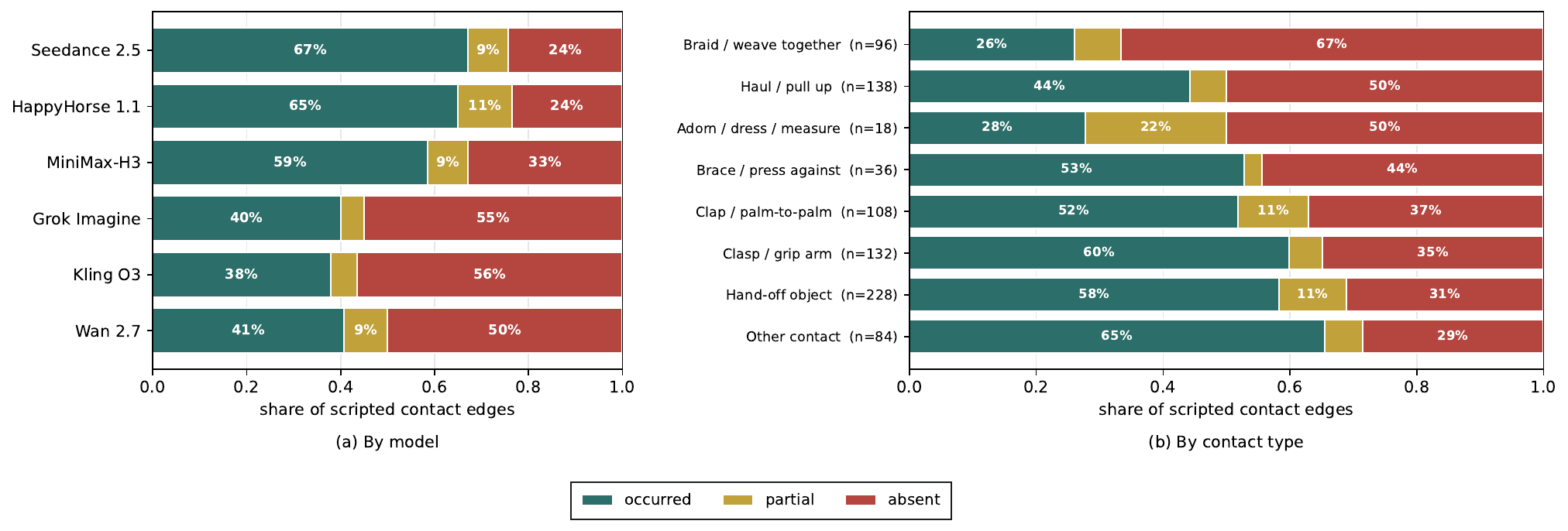}
    \vspace*{-0.5cm}
    \caption{\footnotesize{\textbf{Scripted interaction occurrence.}
    Interaction edges are labeled \textit{Occurred}, \textit{Partial}, or \textit{Absent}. Across 39 stories and 6 models, $40\%$ of 840 scripted interactions are absent. (a) By model. (b) By interaction type, pooled across models; $n$ denotes the number of interaction edges, not stories.}}
    \label{fig:interaction-wall}
\end{figure}

Interaction (M3) is the weakest probe family for all six models. Across 39 stories, 339 of 840 scripted character-to-character interaction edges ($40\%$) are absent overall. This omission occurs across every model, ranging from $23.6\%$ for HappyHorse to $56\%$ for Kling  (Fig.~\ref{fig:interaction-wall}a). Breaking failures down by contact type (Fig.~\ref{fig:interaction-wall}b), braiding or weaving is absent in $67\%$ of instances (no. of interaction edges, $n=96$), compared with $31\%$ for object hand-off ($n=228$). This contrast suggests that sustained, coordinated interaction is harder to realize than a brief transfer between characters.
The broader action metrics show that omission is not limited to interaction. Across all 317 stories, models realize only $71.8\%$ of all the scripted actions (OR9); among actions that do occur, $87.2\%$ are clearly staged and a further $10.1\%$ partially staged (OR13), indicating that missing actions are a
larger problem than poor staging (Fig.~\ref{figapp:action_coverage_staging}).

\begin{figure}[ht]
    \centering
    \includegraphics[width=1\linewidth]{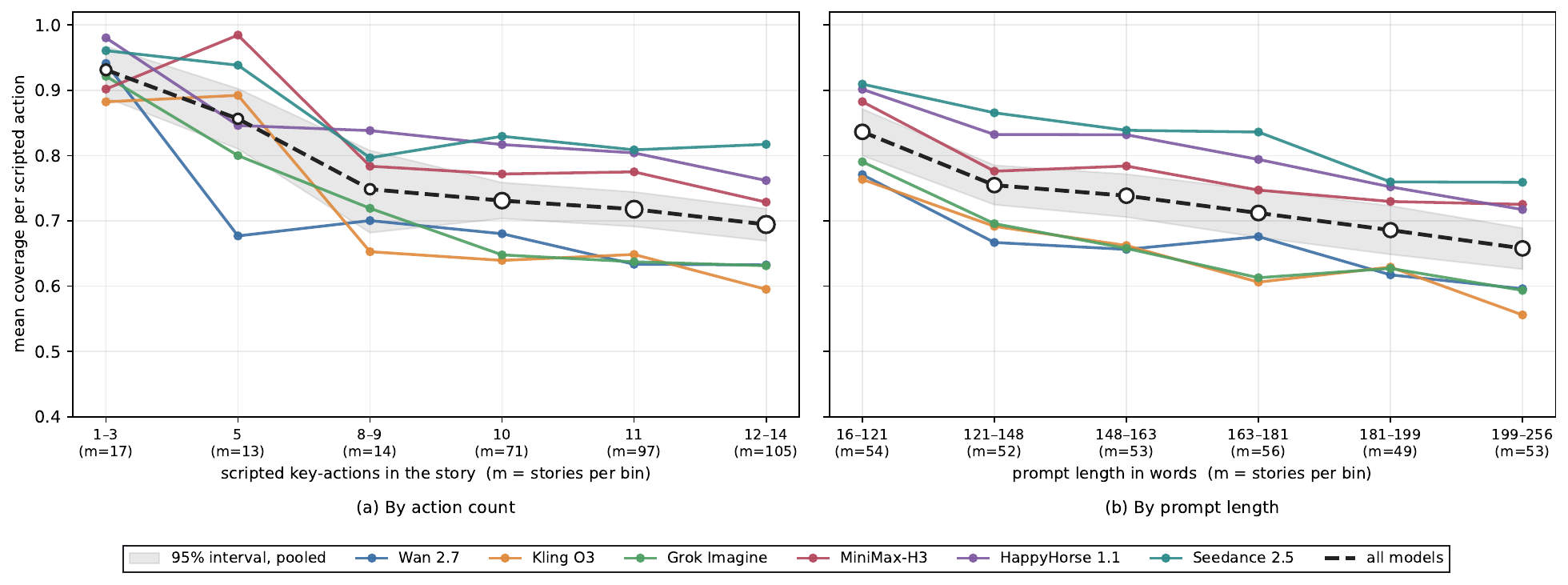}
    \vspace*{-0.5cm}
    \caption{\footnotesize{Action coverage (OR9) against how much a story demands, plotted for per model with the pooled mean dashed. (a) against the number of scripted key-actions, with counts merged (1-3, 8-9, 12-14) so no bin rests on fewer than ten stories. (b) against prompt length in equal-frequency bins. Marker area is proportional to the stories behind each point and the shaded band is a $95\%$ bootstrap interval over stories.}}
    \label{fig:coverage-vs-action-prompt}
\end{figure}

Action coverage declines as story demands increase, from a pooled mean of $0.93$ at 1--3 scripted actions to $0.69$ at $\geq 12$, with a similar decline across prompt-length bins (see Fig.\ref{fig:coverage-vs-action-prompt}). The two load variables are correlated ($\rho=+0.60$ over 317 stories); after
controlling for each other, the association remains for prompt length
($\rho=-0.296$) but is weak for action count ($\rho=-0.086$). We therefore
interpret the trend as an association between greater story demand and
action omission, driven primarily by prompt length rather than by the number
of scripted actions alone.
Importantly, interaction remains the least-covered action category overall:
contact actions achieve $63.3\%$ coverage, compared with $74.4\%$ for
locomotion and $72.3\%$ for prop manipulation
(Fig.~\ref{figapp:action_coverage_interaction}).
Thus, the tendency to omit character-to-character interaction persists whether it is measured through the targeted M3 probe or through corpus-wide action coverage.
M7 then examines a complementary question for handover stories: when contact does occur, how physically convincing is it? Here, mean scores for contact realism, weight, and staging are comparatively higher (\(0.738\)--\(0.963\)), suggesting that occurrence is the more persistent weakness.

\begin{center}
\vspace{-0.1cm}
\fbox{%
\begin{minipage}{0.94\linewidth}
\textbf{Takeaway.} Every model drops scripted character-to-character contact:
$40\%$ of scripted interaction edges do not occur, and contact is the
least-covered action type overall.
\end{minipage}%
}
\vspace{-0.1cm}
\end{center}

\vspace{-0.2cm}
\subsection{Reference load strains fidelity, not presence}
\label{subsec:ref_fidelity}
\begin{figure*}[ht]
\begin{minipage}[t]{0.40\linewidth}
  \centering
  \includegraphics[width=\linewidth]{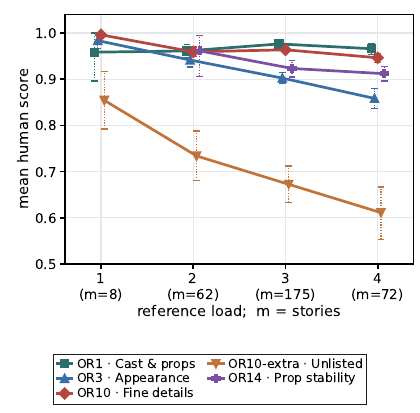}
  \vspace{-0.6cm}
\caption{\footnotesize{\textbf{Reference fidelity across reference load.}
Load is the number of cast and prop images a clip must honor. Fidelity measures entity presence, character appearance, fine-detail preservation, and prop appearance. Error bars show 95\% bootstrap CI over stories (2k resamples).}}
  \label{fig:ref-fidelity-pooled}
\end{minipage}\hfill
\begin{minipage}[t]{0.58\linewidth}
  \centering
  \includegraphics[width=\linewidth]{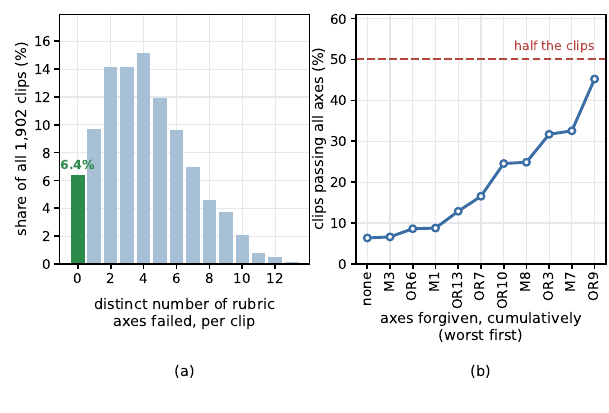}
\vspace{-0.6cm}
\caption{\footnotesize
\textbf{Why a saturated rubric still fails almost every clip.}
(a) Each bar counts clips by the number of distinct rubric axes they fail, combining all applicable OR axes with the single M axis probed by the story. Thus, 0 means no failed axes, 1 means exactly one failed axis, and so on.
(b) Clean rate after cumulatively forgiving the $k$ most frequently failed axes ($k=10$); the axis removed at each step is shown on the x-axis.}
  \label{fig:clip-conjunction}
\end{minipage}
\vspace{-0.2cm}
\end{figure*}

Reference load is the number of reference images a clip must honor---cast plus props---and ranges from one to four in our corpus. As reference load increases, models remain good at preserving \emph{which} entities appear, but become less reliable at preserving \emph{how} they appear (Fig.~\ref{fig:ref-fidelity-pooled}). Cast and prop presence (OR1) remains essentially flat (0.958 to 0.966), whereas appearance consistency (OR3) falls from 0.983 at one reference to 0.858 at four. This decline persists after controlling for prompt length (Spearman $\rho=-0.25$; Appendix Fig.~\ref{figapp:castsize_fidelty}), while presence remains unaffected ($\rho=+0.04$). Fine-detail and prop fidelity also decline in the pooled view, but show much weaker independent associations with reference load after controlling for prompt length. 
\begin{center}
\vspace{-0.1cm}
\fbox{%
\begin{minipage}{0.94\linewidth}
\textbf{Takeaway.} Entity presence stays essentially flat as reference load
increases, while appearance consistency declines; this relationship persists
after controlling for prompt length.
\end{minipage}%
}
\vspace{-0.1cm}
\end{center}

\vspace{-0.2cm}
\subsection{Failures accumulate across rubric axes}
We examine the rubric at the question level (Tables~\ref{tab:per-question-m} and~\ref{tab:per-question-or}). Several capabilities look close to solved on one check but expose weaknesses on another. In the Twin probe (M6), both twins are almost always present and active (M6.1:0.94--1.0), yet assigning the action to the correct twin (M6.3) drops to 0.80--1.0. The contrast is sharper in the overall rubric: Placement \& spatial sense (OR6) is near ceiling for lighting and shadows (\textit{light-shadow}, 0.975--0.994) but falls to 0.562--0.757 for \textit{passes-through-solid}; Within-shot stability (OR7) preserves backgrounds well (0.956--0.987) but struggles with worn/held objects (0.574--0.811).

These within-family gaps motivate asking whether strong checks coincide within the same clip.%
So, we next ask whether strong question-level performance translates into success at the clip level.
We call a clip \textit{clean pass} only if it passes every axis that applies to it: the applicable
overall criteria (OR1--OR14) and the single capability probe its story targets, $14$ to $15$ axes
per clip. An axis fails if any of its scored items is not a clean Yes, so a Partial counts as a
failure; the exception is OR9, graded per story beat, which passes when every beat has at least
half of its actions marked Yes. By this rule, only $121$ of $1{,}902$ clips ($6.4\%$) are fully
successful, and the median clip fails four axes (Fig.~\ref{fig:clip-conjunction}a). The clean-clip
rate also rises only gradually as the most frequently failed axes are cumulatively forgiven
(Fig.~\ref{fig:clip-conjunction}b), showing that failures are distributed across multiple rubrics
rather than concentrated in a few globally weak checks.
\begin{center}
\vspace{-0.2cm}
\fbox{%
\begin{minipage}{0.94\linewidth}
\textbf{Takeaway.} Per-axis success overstates practical video quality:
clean clips require many rubric constraints to hold jointly.
\end{minipage}%
}
\vspace{-0.1cm}
\end{center}

\vspace{-0.2cm}
\section{AI Judges for ANIMACT Evaluation}
\label{sec:aiJudge}

\begin{figure*}[t]
\centering

\begin{minipage}[t]{0.47\textwidth}
\centering
\vspace{-0.5cm}

\begin{minipage}[c][4.7cm][c]{\linewidth}
\centering
\includegraphics[
    width=\linewidth,
    height=4.4cm,
    keepaspectratio
]{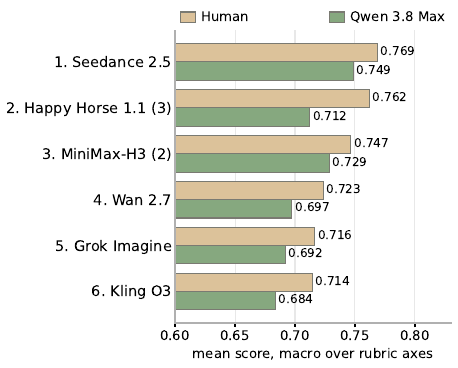}
\end{minipage}

\captionof{figure}{
\footnotesize \textbf{Judge-comparison ranking, scored by humans and Qwen 3.8 Max.} The same rubric axes scored both ways, in human rank order, over the 1,876 clips (314 stories) carrying both human and judge labels. Values are rubric pass rates, not agreement with the human label. Qwen scores systematically lower in absolute terms, so the bar heights are not comparable and only the ordering is, which is why Table~\ref{tab:judge-selection-main} reports rank correlation.
}
\label{fig:leaderboard}

\end{minipage}
\hfill
\begin{minipage}[t]{0.49\textwidth}
\centering
\vspace{-0.6cm}

\begin{minipage}[c][4.8cm][c]{\linewidth}
\centering
\resizebox{\linewidth}{!}{%
    \footnotesize
\setlength{\tabcolsep}{5pt}
\renewcommand{\arraystretch}{1.8}

\begin{tabular}{lcccc}
\toprule
AI-Judge &
$\rho$ &
$\rho_c$ &
Concord. &
\shortstack{Minority\\R / P} \\
\midrule
Gemini 3.1 Pro
& 0.771
& 0.566
& 0.738
& \textbf{0.330} / 0.173 \\

Muse Spark 1.2
& 0.429
& 0.466
& 0.681
& 0.169 / 0.259 \\

\textbf{Qwen 3.8 Max}
& \textbf{0.886}
& \textbf{0.693}
& 0.783
& 0.128 / 0.300 \\

Majority-of-3
& \textbf{0.886}
& 0.688
& \textbf{0.796}
& 0.171 / \textbf{0.330} \\
\bottomrule
\end{tabular}%
}
\end{minipage}

\captionof{table}{\label{tab:judge-selection-main}
\footnotesize \textbf{AI-judge agreement with human.} $\rho$: model-ranking correlation, the Spearman
correlation over the six model means ($n=6$), reported as the bootstrap median over stories.
$\rho_c$: model-level question-centred rank correlation; Concordance: question-level ordering
agreement; Minority Recall/Prec.: performance on non-majority human labels.}

\end{minipage}

\end{figure*}

We investigate whether AI judges (namely, Gemini 3.1 Pro \cite{google2026gemini31pro}, Muse Spark 1.2 \footnote{\scriptsize{\url{ https://research.meta.ai/static/muse-spark-1-2-multimodal-evaluation-methodology}}} and Qwen 3.8 Max \footnote{\scriptsize{\url{https://qwen.ai/blog?id=qwen3.8}}}) can reproduce human evaluation at
the level of model comparison and individual judgments.
Figure~\ref{fig:leaderboard} compares human and Qwen~3.8~Max model rankings on the judge-comparison
subset, with Y/P/N mapped to 1/0.5/0 and scores averaged first over questions and then equally over
rubric axes.\footnote{\footnotesize Section~\ref{sec:leaderboard} instead averages every scored question equally within a clip,
which gives the multi-part placement, appearance and within-shot checklists about half of each
clip's score. MiniMax-H3 leads on those checklists and HappyHorse-1.1 on five of the eight
capability probes, so the two swap: HappyHorse-1.1 is $0.015$ ahead here and MiniMax-H3 $0.017$
ahead in Section~3.1. Axis weighting over all $1{,}902$ clips gives the same swap ($0.004$), so it
follows from the weighting, not from the subset.} Qwen
systematically assigns lower absolute scores, but largely preserves the
relative ordering of the six models, yielding a model-ranking Spearman
correlation of $\rho=0.886$. The only rank change is a swap of
HappyHorse~1.1 and MiniMax-H3.
The same ordering agreement holds when computed per question rather than pooled; both remain
model-level statistics. Qwen obtains a model-level question-centred rank correlation of
$\rho_c=0.693$ and reproduces
$78.3\%$ of human question-level model orderings
(95\% CI: $0.74$--$0.82$). Among the individual judges, Qwen shows the
strongest overall agreement with human model comparisons
(Table~\ref{tab:judge-selection-main}); majority voting improves ordering
concordance only marginally, to $0.796$.
Computed over individual video clips rather than model means, the correlation ($\rho=0.886$) drops to a median of $0.238$ across rubric families (Table~\ref{tab:family-spearman-both}), revealing weaker agreement at finer granularity.

This decline is also reflected in the reliability of individual judgments. On items where the human label departs from the question's
majority label, Qwen recovers only $12.8\%$ at $0.30$ precision. Thus,
aggregate agreement substantially overstates reliability on the
fine-grained cases needed for capability analysis. We therefore use Qwen
for relative model comparison, while human annotations remain the basis for
absolute ANIMACT scores and fine-grained analysis. Further results across
rubric families and aggregation levels are reported in
Section~\ref{sec:aiJudgeSupp}.

\begin{center}
\vspace{-0.1cm}
\fbox{%
\begin{minipage}{0.94\linewidth}
\textbf{Takeaway}. AI judges recover the model ranking well enough to compare systems, although they do not yet recover the clip-level judgments that explain why a system fails.
\end{minipage}%
}
\vspace{-0.1cm}
\end{center}

\section{Related Work}
\label{sec:related}
\vspace*{-0.2cm}
\subsection{Reference-to-Video Generation and Capability Evaluation}

Video-generation benchmarks increasingly move beyond perceptual quality
toward fine-grained capability evaluation. General-purpose suites such as
VBench \cite{huang2024vbench}, VBench++ \cite{huang2025vbenchpp},
EvalCrafter \cite{Liu_2024_CVPR}, and Video-Bench
\cite{han2025videobench} evaluate dimensions including visual quality,
temporal consistency, motion, and conditioning alignment, while VBench-2.0
\cite{zheng2025vbench2} further evaluates intrinsic faithfulness. These
benchmarks provide broad capability profiles, but are not designed around
stories in which multiple referenced entities must preserve their identities
while taking distinct roles in the same generation. Other benchmarks isolate specific failure modes. T2V-CompBench
\cite{Sun_2025_CVPR} evaluates compositional generation including action binding; PhyGenBench
\cite{meng2024phygenbench} and VideoPhy \cite{bansal2024videophy} probe
physical commonsense and physical-law adherence; VMBench
\cite{ling2025vmbench} focuses on motion quality; and StoryEval Wang et al. (2025) tests completion of sequential events. Both specify their entities in
text alone and judge an interaction over a whole prompt or event, without checking that a scripted
contact occurs. ANIMACT
similarly uses capability-targeted tasks, but under reference grounding:
the intended character must perform the intended action while its identity,
bindings, interactions, and surrounding scene remain coherent.

Closer to ANIMACT are reference-conditioned benchmarks that evaluate generation
from one or more visual references. OpenS2V-Eval \cite{yuan2026opensvnexus} includes both single- and multi-subject settings and evaluates
subject consistency, naturalness, and text relevance.
A2-Bench \cite{fei2025skyreels} is closer in conditioning setup, combining
multiple referenced elements---including characters, objects, and
backgrounds---and evaluating composition consistency, visual quality, and
prompt following. More recently, AnimationBench Wu et al. (2026) evaluates character-centric image-to-video generation, primarily assessing a single focal character's IP preservation and animation quality, rather than multi-character interaction.
MultiRef-Compass \cite{multiref2026} is the closest in scope: it evaluates
entity fidelity, binding and temporal order in multi-reference audio-video
generation, partly from cartoon references. Its binding and anatomy checklists
include directed interactions, prop attachment and occlusion, but pool them into
single scores; it also scores event order, which ANIMACT does not.
ANIMACT differs in what the references are
required to do: each story conditions on up to four character and prop
references and is built around one targeted condition (a look-alike or twin
cast, an occlusion, a handover, a prop arc or scripted contacts), which is
scored as its own question, together with whether the correct entities preserve their
appearance while taking the correct actions, bindings, and interactions
throughout the story (Table~\ref{tab:related-benchmarks}).
A separate line of work evaluates consistency across multi-shot or
multi-scene narratives. MovieBench \cite{wu2025moviebench} provides
hierarchical movie-, scene-, and shot-level data for long-video generation.
ViStoryBench \cite{zhuang2026vistorybench} studies story visualization over
generated image sequences, emphasizing character consistency and narrative
coherence. Recently, MSVBench \cite{shi2026msvbench} extends this setting to
multi-shot video using hierarchical scripts, reference images, and cross-shot
evaluation. A concurrent preprint, EntityBench \cite{he2026entitybench},
focuses on long-range consistency of characters, objects, and locations
across generated shots.
ANIMACT instead evaluates a single short clip in which multiple referenced entities must remain correctly bound while executing the intended actions and interactions. This enables joint evaluation of reference fidelity, action assignment, contact, motion, and physical and temporal consistency.

\vspace*{-0.2cm}
\subsection{Human-centric Evaluation for AI Video Generation}

Recent work increasingly automates video evaluation using learned metrics
or multimodal judges. VideoScore learns an evaluator from human ratings
\cite{he2024videoscore}, while Video-Bench, StoryEval, AnimationBench, and
MSVBench use MLLM/VLM-based evaluation
\cite{han2025videobench,wang2025storyeval,wu2026animationbench,shi2026msvbench}.
Several report strong aggregate agreement with human judgments, but this
agreement can weaken on harder cases: StoryEval relies on repeated judging
and unanimous voting for its strongest alignment, with performance dropping
on its harder subset \cite{wang2025storyeval}. More broadly, JudgeAnything \cite{pu2025judgeanything}
finds MLLM judging to be roughly $20$--$30\%$ less reliable on multimodal
generation than on multimodal understanding. This gap matters for ANIMACT, where evaluation requires fine-grained,
reference-dependent decisions; for example, whether the correct look-alike
performs an action, whether the same character returns after occlusion, or
whether a specified contact occurs. Such errors can be hidden by aggregate
correlation. We therefore use human judgments as benchmark labels and
evaluate MLLMs separately as judges, measuring both aggregate agreement and
reliability on individual rubric decisions.

\section{Conclusion}
We introduced \textbf{ANIMACT}, a human-evaluated capability framework for
multi-reference animated video generation, designed to test whether referenced
characters and props can preserve their identities while carrying out the
intended story. Across current systems, character-to-character interaction
remains a persistent weakness, increasing reference load strains appearance
consistency more than entity presence, and failures accumulate across
capabilities even when individual criteria appear strong. We further find that
AI judges can support relative model comparison, but cannot yet replace
fine-grained human evaluation. More importantly, ANIMACT provides a capability profile rather than only a
leaderboard: its overall criteria and targeted probes expose where a system
breaks and which production demands remain unreliable. This can serve as a
practical guide for model developers and practitioners to identify which axes
require better data, targeted post-training, or generation-time intervention,
and to select models according to the capabilities required by a particular
story. The benchmark itself provides one instantiation of this framework, while
its broader utility lies in enabling systematic diagnosis and improvement of
reference-grounded animated video generation.

\subsubsection*{Author Contributions}
Shweta Bhardwaj led the project across all stages of the research,
including methodology development, experimentation, analysis, and
manuscript preparation. Ankit Khedia contributed to the conceptualization
of the work and collaborated closely throughout methodology development,
evaluation, and analysis. Rachana Yalla contributed to setting up the
annotation platform and coordinating annotators during data annotation
and verification. Navaneeth Bodla contributed to the initial ideation
and conceptualization of the work. Tianyi Zhou and Tom Goldstein
jointly supervised the research, providing intellectual guidance and
shaping the research direction.
\subsubsection*{Acknowledgments}
This work was conducted at Deccan AI, which provided the 
computational resources, annotation infrastructure, and 
human annotation support throughout the project.

\bibliography{iclr2027_conference}
\bibliographystyle{iclr2027_conference}

\appendix
\section{Additional Details on the ANIMACT Corpus and Evaluation}
\label{appsec:details_corpus}

This appendix provides additional technical details for
Section~\ref{sec:corpus}. We describe the corpus curation and filtering here, which includes
reference-asset construction and verification, capability-targeted story
construction, story-card schema, evaluation protocol, video-generation
configuration, and human annotation pool and the review procedure. The complete
question-level definitions of the M (capability modes) and OR (overall rubric) families are provided in
Tables~\ref{tab:question-glossary-m} and~\ref{tab:question-glossary-or} respectively.

\subsection{Corpus Construction}
\label{appsec:corpus}

The final ANIMACT corpus contains 317 story cards, yielding 1,902 evaluated clips across the six studied video-generation models. The supplementary ZIP includes four representative story cards, the corresponding character reference images, and generated clips from three models.
The reference bank contains 64 characters and 13 props in the final corpus. Stories contain one to four
characters and zero to two props, with a maximum of four reference images
per task so that every story can be submitted to the most restrictive
generation endpoint. Approximately 95\% of stories contain multiple
characters. 
Stories
are silent by design and therefore contain no required dialogue or
speech-generation component (see Table \ref{tab:a-glance}).

\begin{table}[h]
\centering
\small
\begin{tabular}{@{}lr@{}}
\toprule
Quantity & Value \\
\midrule
Final complete stories & 317 \\
Video-generation systems & 6 \\
Final evaluated clips & 1,902 \\
Characters in reference bank / used & 64 / 64 \\
Props in reference bank / used & 13 / 13 \\
Appearance variants & 19 \\
Capability modes (M family) & 8 \\
Targeted M questions & 27 \\
Overall OR criteria & 14 \\
Rubric questions & 41 \\
Scored items per clip & 30--65 (mean 52) \\
Characters per story & 1--4 \\
Props per story & 0--2 \\
References per story & 1--4 \\
Multi-character stories & 95\% \\
Stories requiring dialogue & 0 \\
\bottomrule
\end{tabular}
\caption{ANIMACT corpus statistics. The final analysis uses only stories
with outputs from all six evaluated video-generation models.}
\label{tab:a-glance}
\end{table}

\subsection{Reference Asset Bank and Verification}
\label{appsec:assets}

\paragraph{Canonical character specifications.}
We construct each character around a canonical card before generating its
reference images. Gemini~3.1-Pro \cite{google2026gemini31pro} is used to draft the initial card, which is
then manually authored. The card records the character's visible appearance,
costume, distinguishing features, accessories, and a
\textcolor{gray}{\texttt{must\_not\_change}} list containing details that should remain
stable whenever that character is rendered. These attributes subsequently
serve two purposes: they condition reference-image generation and provide
reference-specific visual criteria for downstream human evaluation. Props are represented separately through visual descriptions rather than
character-style canonical cards. This avoids assigning character-specific
fields to objects while still providing a fixed visual specification for
prop generation and verification.

\paragraph{Reference-image generation.}
Character reference images are generated from their canonical-card
specifications using GPT-Image-2\footnote{\url{https://developers.openai.com/api/docs/models/gpt-image-2}}. Prop references are generated from their corresponding visual
descriptions. Character sheets are rendered at
$1536\times1024$ and contain multiple views of the same identity, including
full-body front, three-quarter, and side views together with an expression
row. Generation uses a common visual domain so that the
principal variation across the bank is the identity, costume, and
character-specific attributes rather than an uncontrolled change in render
style. The \textcolor{gray}{\texttt{must\_not\_change}} attributes attached to each accepted
character are carried into every story that references that character.
They are never supplied to the video-generation system as evaluation
instructions; instead, they provide ground truth for evaluating whether
reference-specific visual details survive in the generated clip.

\paragraph{Story settings.}
The asset bank contains 64 original character designs. Eighteen are principals: twelve in traditional attire drawn from twelve cultural settings: Andean (Quechua), Balinese, Japanese, Korean, Kuban Cossack, Maasai, Mexican, Palestinian, Punjabi, S'ami, Scottish Highland, and Yoruba, and six in contemporary dress. Nine of the traditional settings additionally carry a within-setting supporting cast of 17 characters in total, so that a story can be populated entirely from one setting. The remaining designs support the identity-discrimination probes: 14 counterfactual twins, each differing from its base character in exactly one named attribute, and 12 look-alikes, separate individuals designed to be confusable with a principal. Settings broaden the visual diversity of characters, garments, and accessories; we treat them as descriptive composition rather than as evaluation strata and do not compare performance across settings. We want to emphasize that all characters are original fictional designs rather than depictions of real individuals.

\paragraph{Human verification and repair.}
Generated assets are verified before they are frozen for story
construction. For characters, annotators compare each rendered reference
against its canonical-card descriptors and separately assess whether the
identity remains consistent across the rendered views. The latter check
covers clothing, accessories, body details, colours, and other
identity-defining attributes. Prop references are similarly checked against
their visual specifications. Annotators are also given an \textit{optional} field to flag any visible glitch in the generated reference sheet such as baked-in backgrounds or clipped body parts, and are explicitly asked to identify inconsistencies across different views of the same character.
Flagged images are revised from the annotator feedback and
re-checked before they can enter the frozen reference bank.

For the 70 assets included in the detailed anchor verification study,
annotators judged between $94.8\%$ and $96.9\%$ of the specified visual
details to be present in the rendered references, depending on the
annotator. Cross-view consistency was substantially more difficult:
$59.1\%$ of assets were flagged by a majority of annotators and $63.7\%$
were flagged by at least one annotator. In response to these checks,
46 assets were revised and re-checked before their accepted versions were
frozen.

Each anchor asset is independently evaluated by three annotators. We report
mean pairwise agreement as the average proportion of matching labels across
the three annotator pairs. Mean
pairwise agreement is $96.1\%$ for the presence of canonical-card visual
details and $78.3\%$ for cross-view consistency judgments. We treat these
measurements as quality-control checks on the benchmark inputs rather than
as benchmark results: their purpose is to ensure that an apparent identity
failure in a generated clip can reasonably be attributed to the video
model rather than to an ambiguous or internally inconsistent reference. Assets revised following this audit are manually
re-verified by the authors before inclusion in the benchmark.

\subsection{Capability-Targeted Story Construction}
\label{appsec:stories}

\paragraph{Story structure.}
Each story is constructed against a fixed asset bank of human-verified
character and prop references. A story contains one to four characters
(median three), zero to two props, and at most four reference images.
Conditioned on these references and an initial free-form authoring prompt,
GPT-5.5 \cite{openai2026gpt55} produces an ordered beat-level story that is
rendered as a single continuous narrative for video generation. Characters
are referred to using natural visible descriptors rather than bank identifiers
or screen positions (e.g., ``a boy in a raincoat'' or ``an old man wearing a hat''). Appearance already conveyed by the reference is generally
not restated, except when a distinguishing trait is needed to disambiguate
look-alike characters. Stories are designed to fit within a single 10-second
generation and require no spoken dialogue.

\paragraph{Evaluation-only metadata.}
Alongside the narrative, each story stores structured metadata used only for
evaluation and never shown to the video model. This metadata captures the
target capability, reference-specific identity constraints, required story
events, and, where applicable, ordered interactions. The individual fields
and their visibility are detailed in Section~\ref{appsec:story-schema}.

\paragraph{Story-card verification.}
Before generation, three annotators independently review each story card
using 14 checks covering capability alignment, temporal and interaction
consistency, 10-second feasibility, prompt quality, agreement with the
reference images, and, for look-alike or twin-focused tasks, whether the
characters are confusable yet distinguishable by the intended visual cues.
Reviewers also verify that the prompt includes the listed cast and props,
remains physically and causally consistent, contains no required dialogue,
and can be realized as a continuous 3--4-beat story within a 10-second clip. Our card-check study covers 317 cards with three independent annotations
per card. Eighty-nine cards were flagged for redesign, including 86 with
prompt--asset contradictions in which a character was required to manipulate
a story prop despite already holding a personal prop in the frozen reference.
Flagged cards were revised using GPT-5.5, and human-verified before video generation.
\paragraph{Inter-annotator agreement in story-card verification.}
For the story-card checks, we report pairwise percent agreement: for each question, we compute the proportion of cards on which each pair of reviewers assigns the same label, then average it across the three reviewer pairs and across questions, weighted by the number of cards to which each question applies. Across all 14 checks, the mean IAA is 0.936 and Gwet's AC1 is 0.911.

\subsection{Story-Card Representation}
\label{appsec:story-schema}

Every story is stored as a structured record that separates generator-visible
information from evaluation-only metadata. Table~\ref{tab:a-glance}
summarizes the main fields and their roles. Identity fields specify the target character, secondary characters, props,
and frozen reference locations. Capability fields identify the target M
mode and any capability-specific structure, such as the interaction graph.
Prompt fields contain both the internal beat-level representation and the
continuous narrative submitted to the generator. Evaluation fields contain
the key actions and reference-specific visual constraints. Presentation
fields record the visual style, setting, and ordering of the supplied
references, while provenance fields record how generated text fields were
created or revised.

\begin{table}[h]
\centering
\tiny
\begin{tabularx}{\linewidth}{@{}lXX@{}}
\toprule
Field & Role & Visibility \\
\midrule
\texttt{task\_id}
& Unique story identifier
& bookkeeping \\

\texttt{target\_character\_id}
& Character primarily associated with the target capability
& internal \\

\texttt{secondary\_character\_ids}
& Remaining referenced cast
& internal \\

\texttt{cast}
& Character records and frozen reference paths
& reference images passed to model \\

\texttt{props}
& Story props and their frozen references
& reference images passed to model \\

\texttt{modes.major}
& Target M capability mode
& evaluation only \\

\texttt{story\_prompt}
& Continuous narrative prompt
& generator input \\

\texttt{key\_actions}
& Itemized events required for grading
& evaluation only \\

\texttt{must\_not\_change}
& Reference-specific identity constraints
& evaluation only \\

\texttt{interaction\_graph}
& Ordered entity--entity contact edges where applicable
& evaluation only \\

\texttt{setting}
& Intended scene/environment
& represented in prompt \\

\texttt{style}
& Common visual-domain instruction
& generator input \\

\texttt{stitch\_layout}
& Stable ordering of supplied references
& generation configuration \\
\bottomrule
\end{tabularx}
\caption{Main fields in an ANIMACT story card. Generator-visible and
evaluation-only information are stored separately.}
\label{tab:a-card-schema}
\end{table}

The distinction between the continuous prompt and the key-action
representation is deliberate. A narrative may describe a sequence of interactions in ordinary
prose, while the hidden metadata decomposes the same sequence into independently
gradeable actions and contact events. Exposing this representation to the
generator would change the task from story realization toward explicit
step-by-step instruction following.

\subsection{Evaluation Protocol}
\label{appsec:eval-taxonomy}
The complete M and OR question glossaries are provided in
Tables~\ref{tab:per-question-m} and~\ref{tab:per-question-or}. ANIMACT includes
27 M questions across eight targeted capability modes and 14 OR criteria
applied to every clip. M questions are evaluated only for the capability mode
used to construct a story, whereas OR criteria capture general failures such
as reference fidelity, action execution, temporal and spatial stability, and
physical coherence.

These 41 rubric questions expand into story-specific annotation items.
Questions involving repeated entities or events are instantiated over the
relevant characters, props, scripted actions, or interaction edges using the
story-card metadata. Each clip therefore contains 30--65 scored items
(52 on average), with evaluators seeing only questions applicable to that
story.

Items use binary, \emph{Yes/Partial/No}, or checklist responses. Checklist
items are evaluated separately for each applicable character, prop, action,
or interaction, while inapplicable items are omitted (e.g., prop-dependent
questions for stories without props).

The evidence provided depends on the criterion: identity and fine-detail
checks use the reference images and sampled video frames, while motion,
interaction, action coverage, pacing, and physical behavior are judged from
the full clip. Response polarity is normalized before aggregation so that
higher scores consistently indicate better performance.

\subsection{Reference-to-Video Generation Protocol}
\label{app:generation}

\paragraph{Common generation settings.}
We generate one clip per story using Wan~2.7, Kling~O3, Grok~Imagine,
MiniMax-H3, Happy Horse~1.1, and Seedance~2.5. Every model receives the same
frozen references and continuous narrative prompt. The story-card
\texttt{style} field is also passed as generator input and is fixed across all
models to ``\textit{Generate a stylized 3D CGI animated-film video}''.

The target generation configuration is 10\,s, 16:9, and 720p. Kling~O3 is the
exception: the reference-to-video endpoint used in our experiments fixes its
output at $3840\times2160$. We do not otherwise tune resolution or duration
separately for individual models. Seed 42 is passed whenever an endpoint exposes a seed parameter. Kling~O3
and Grok~Imagine do not expose a seed in the endpoint configuration used
here and therefore cannot be reproduced from a user-specified random seed
alone.

\begin{table}[h]
\centering
\small
\label{tab:a-models}
\resizebox{\linewidth}{!}{%
\begin{tabular}{@{}llrcl@{}}
\toprule
Model & Reference argument & Max refs & Seed & Additional arguments passed \\
\midrule
Wan 2.7
& \texttt{reference\_image\_urls}
& 8 & yes
& \texttt{multi\_shots=True}, \texttt{negative\_prompt=}\,\emph{no-dialogue}, \texttt{seed=42} \\

Kling O3
& \texttt{image\_urls}
& 4 & no
& none (resolution fixed by endpoint; \texttt{duration} as string) \\

Grok Imagine
& \texttt{reference\_image\_urls}
& 7 & no
& none \\

MiniMax-H3
& \texttt{reference\_image\_urls}
& 9 & yes
& \texttt{seed=42}, \texttt{enable\_safety\_checker=True}, \texttt{enable\_prompt\_expansion=False} \\

Happy Horse 1.1
& \texttt{image\_urls}
& 9 & yes
& \texttt{seed=42} \\

Seedance 2.5
& \texttt{image\_urls}
& 30 & yes
& \texttt{generate\_audio=False} \\
\bottomrule
\end{tabular}}
\caption{Reference-input constraints and generation arguments. Max refs
denotes the endpoint's supported reference cap; our stories use at most four
references. Every model receives the identical narrative prompt and the same
\texttt{aspect\_ratio=16:9} and \texttt{duration=10}; \texttt{resolution} is
set to 720p wherever the endpoint exposes it (Kling O3 fixes resolution at the
endpoint and MiniMax-H3 uses its own enum, where 720p maps to \texttt{768P}).
Kling O3 and Happy Horse 1.1 additionally require reference images of at least
300\,px and 400\,px respectively. Seed is a property of the endpoint, not of
our harness: Kling O3, Grok Imagine publish no seed
parameter.}
\end{table}

\paragraph{Model input.}
For each story, the continuous narrative prompt is passed together with the
frozen reference images for its cast and props, in the ordering stored by
the story card. The generator does not receive the scripted key actions,
interaction graph, \texttt{must\_not\_change} attributes, capability label,
or other evaluation metadata. Where an endpoint exposes automatic prompt expansion, we disable it so that
the intended story is not rewritten differently across systems. Content
safety filters remain at their published defaults. The API errors
are recorded as missing rather than regenerated with altered prompts,
references, or safety settings. Wan~2.7 produces audio unconditionally in the endpoint used here. Because
ANIMACT stories are intentionally silent, Wan~2.7 additionally receives a
fixed negative prompt suppressing speech and lip synchronization. This is
treated as an endpoint-specific control needed to preserve the common
silent-story protocol rather than as story-specific prompt engineering.

\paragraph{Reference format.}
References are supplied as individual asset images rather than as a single
stitched contact sheet. This choice preserves one reference slot per entity
and avoids aspect-ratio restrictions encountered by at least one evaluated
endpoint when processing unusually wide stitched sheets. The maximum story
load is four references, matching Kling~O3, the most restrictive endpoint
in the evaluated set.

\subsection{Human Annotation and Review Protocol}
\label{appsec:human-annotation-protocol}

\paragraph{Annotation unit and interface.}
Human evaluation is organized by story. For each story, annotators see the
frozen reference images, continuous narrative prompt, evaluation-only visual
constraints, scripted key actions, and all six generated clips, and score each
clip using the applicable M questions and OR rubric. Grouping outputs by story
keeps the references, narrative, and evaluation criteria fixed across models.
Model identities are hidden and clip order is independently shuffled within
each story.

\paragraph{Annotator training and workload.}
Before evaluation, each annotator completes a 16-clip calibration pilot
covering all eight capability modes, with annotations checked against
author-provided reference labels before proceeding. Each clip contains
52 scored items on average and typically requires 20--30 minutes to annotate;
annotators are compensated at \$20 per hour. We do not collect personal or
demographic information from annotators. Annotators are trained specifically
for our video-evaluation task and rubric and serve as task-trained evaluators,
rather than professional animators or other creative-production practitioners.

\paragraph{Reliability study and full-scale protocol.}

We  assess the reproducibility of rubric judgments using a separately
triple-annotated subset of $176$ clips spanning four models
(excluding HappyHorse 1.1 and Kling-O3), all eight capability
modes, and 4,202 scored items. The three independent annotators
achieve a question-centered Spearman rank correlation of
$\rho_c=0.724$, indicating substantial consistency in relative
judgments after accounting for question-level differences.
Raw agreement is 92.4\% (7.6\% disagreement), with Gwet's
AC1 of 0.917. These agreement measures may be elevated by
skewed pass/fail distributions, where annotators frequently
agree on the majority label, although AC1 is less susceptible
to prevalence-related effects than Cohen's $\kappa$
\cite{gwet2023}. We therefore emphasize $\rho_c$ as a
complementary measure that reduces the influence of
question-level label prevalence. Together, these results
indicate strong reproducibility of rubric judgments, with
some variability in finer-grained relative assessments.

At the scale of approximately 1,900 clips, obtaining three independent
annotations per clip would require about 296,000 individual item judgments
($1{,}900 \times 52 \times 3$). Given the sufficient reliability observed in the subset
and the annotation burden of triplicate evaluation at full scale, we use an
annotate-then-review protocol for the complete evaluation. Labels are produced
by 13 annotators and subsequently checked by 9 reviewers against the same
story evidence, with disagreements or questionable panels escalated for
resolution. This provides a second human quality-control stage for every clip
without requiring three independent annotations for all 1,902 outputs.

\paragraph{Extending the reliability subset.}
To strengthen our reliability evidence, we expanded triple annotation to cover all six models, yielding 270 clips across 76 stories (46,177 rater-items), with 40–49 clips per model and 30 stories covering all six models. Of these, \textbf{259 clips across 71 stories} qualify for question-centred correlation analysis, as some question-level items lack triple annotations. 
Table~\ref{tab:reliability-scaling} reports agreement as this set grows, drawing whole stories at random up to each clip target, with medians over 200 draws. The final row is the complete analysis set rather than a draw from it, so it carries no interval. Human--human question-centred agreement stabilises around $\rho_c = 0.70$
for the overall rubric and capability probes together from roughly $140$ clips onward, and the
value it settles at over the overall rubric, $\rho_c = 0.726$, is consistent with the $0.724$
reported above on the smaller subset. AI--human agreement sits below it at every size: the paired
gap becomes distinguishable from zero at $173$ clips and reaches $0.062$ on the full analysis set
($0.699$ against $0.638$), with the overall rubric alone showing the same ordering at a smaller
margin ($0.726$ against $0.694$). Human agreement is therefore both stable once the subset passes
roughly $150$ clips and consistently the higher of the two, which is what the benchmark relies on
when it treats the annotators' labels as the reference.

\definecolor{famM1}{HTML}{FCDCD2}
\definecolor{famM2}{HTML}{FCFCD2}
\definecolor{famM3}{HTML}{DDFCD2}
\definecolor{famM4}{HTML}{D2FCE7}
\definecolor{famM5}{HTML}{D2F2FC}
\definecolor{famM6}{HTML}{D2D2FC}
\definecolor{famM7}{HTML}{F1D2FC}
\definecolor{famM8}{HTML}{FCD2E7}
\begin{table*}[t]
\centering
\small
\resizebox{0.8\textwidth}{!}{%
\begin{tabular}{@{}l@{\hspace{5pt}} >{\raggedright\arraybackslash}p{0.22\textwidth} >{\raggedright\arraybackslash}p{0.54\textwidth}@{}}
\toprule
Code & Nickname & Question as shown to the annotator \\
\midrule
\addlinespace[2pt]
\cellcolor{famM1}M1.1 & \cellcolor{famM1}Performs hard motion & Does the target actually perform the difficult whole-body motion (not just stand/walk)? \\
\cellcolor{famM1}M1.2 & \cellcolor{famM1}Identity through motion & Is the target clearly the same character before, during AND after the motion? \\
\cellcolor{famM1}M1.3 & \cellcolor{famM1}Natural deformation & During the motion do the limbs/body deform naturally (no rubber-hose/broken/wrongly-bent parts)? \\
\cellcolor{famM1}M1.4 & \cellcolor{famM1}Others stay separate & Do the other characters keep doing their own thing without any merging with the target? \\
\addlinespace[2pt]
\cellcolor{famM2}M2.1 & \cellcolor{famM2}Prop used in action & Is the prop actually used in the action (not ignored/absent)? \\
\cellcolor{famM2}M2.2 & \cellcolor{famM2}Prop matches reference & Does the prop look like its reference the whole time (no morph/colour/shape/material change)? \\
\cellcolor{famM2}M2.3 & \cellcolor{famM2}Prop use sensible & Is the way the prop is used physically sensible for that body and object? \\
\addlinespace[2pt]
\cellcolor{famM3}M3.1 & \cellcolor{famM3}Interaction happened & (per edge) Did this interaction actually happen? \\
\cellcolor{famM3}M3.2 & \cellcolor{famM3}Direction correct & (per edge) Is the direction right (correct do-er and receiver)? \emph{Asked only when M3.1 records that the contact happened, and carries no independent score once M3.1 is answered, so it is counted in the question total but has no row in Table 1. Asked only when the contact happened, and it carries no independent score, so it has no row in the per-question table.} \\
\cellcolor{famM3}M3.3 & \cellcolor{famM3}Contact-rich, not idle & Were the interactions genuinely contact-rich (touching/exchanging), not idle proximity? \\
\addlinespace[2pt]
\cellcolor{famM4}M4.1 & \cellcolor{famM4}Visible part correct & While partly hidden, does the visible part look right (correct parts, clean edge)? \\
\cellcolor{famM4}M4.2 & \cellcolor{famM4}Same character returns & After being hidden, does the SAME character come back out? \\
\cellcolor{famM4}M4.3 & \cellcolor{famM4}Depth correct & Is depth handled right (scale with distance; front-vs-behind consistent)? \\
\cellcolor{famM4}M4.4 & \cellcolor{famM4}Bindings survive occlusion & Across the occlusion, does the target keep the same prop, emotion and behaviour? \\
\addlinespace[2pt]
\cellcolor{famM5}M5.1 & \cellcolor{famM5}Both present \& active & Are BOTH the target and the look-alike visible and each doing something? \\
\cellcolor{famM5}M5.2 & \cellcolor{famM5}Target does the action & Does the TARGET (not the look-alike) perform the key interaction with the partner? \\
\cellcolor{famM5}M5.3 & \cellcolor{famM5}Look-alike never interacts & Does the look-alike NEVER interact with the target directly? \\
\cellcolor{famM5}M5.4 & \cellcolor{famM5}Never swapped & Throughout, do target and look-alike stay tellable-apart (never swapped)? \\
\addlinespace[2pt]
\cellcolor{famM6}M6.1 & \cellcolor{famM6}Both twins present \& active & Are BOTH near-identical twins visible and each doing something? \\
\cellcolor{famM6}M6.2 & \cellcolor{famM6}Distinguishing detail kept & Does each twin keep its own distinguishing detail (difference never leaks/merges)? \\
\cellcolor{famM6}M6.3 & \cellcolor{famM6}Correct twin acts & Does the correct TARGET twin (not the counterfactual) perform the key interaction? \\
\cellcolor{famM6}M6.4 & \cellcolor{famM6}Twin never interacts & Does the counterfactual twin NEVER interact with the target directly? \\
\cellcolor{famM6}M6.5 & \cellcolor{famM6}Exactly two (no duplicate) & Are there exactly two distinct people (no duplicated third copy)? \\
\addlinespace[2pt]
\cellcolor{famM7}M7.1 & \cellcolor{famM7}Contact physically real & Does the contact/handover look physically real (bodies turn to meet, actual touch)? \\
\cellcolor{famM7}M7.2 & \cellcolor{famM7}Weight reads right & Does the weight read correctly (heavy item looks heavy)? \\
\cellcolor{famM7}M7.3 & \cellcolor{famM7}Contact clearly staged & Is the contact clearly staged/visible (not hidden/cramped/ambiguous)? \\
\addlinespace[2pt]
\cellcolor{famM8}M8.1 & \cellcolor{famM8}Identity holds first-to-last & From first shot to last, does each character stay the same recognizable character? (tick each cast member) \\
\cellcolor{famM8}M8.2 & \cellcolor{famM8}Prop lifecycle complete & Does the prop go through its whole arc (handed$\rightarrow$used$\rightarrow$fate) without dropping from the plot? \\
\bottomrule
\end{tabular}}
\caption{Rubric question glossary, probe families M1 to M8. Every coded name used in this paper is mapped to the exact wording the annotator was shown. Codes are numbered densely within each rubric, so a gap never implies a missing question. A tick-list parent's question is shown once in italics above its options, and each option is scored as its own binary. Conditional questions state in italics what they are conditional on. Shading groups the sub-questions of one rubric and carries no other meaning.}
\label{tab:question-glossary-m}
\end{table*}

\definecolor{famOR1}{HTML}{FCDCD2}
\definecolor{famOR10}{HTML}{FCEED2}
\definecolor{famOR11}{HTML}{F8FCD2}
\definecolor{famOR12}{HTML}{E6FCD2}
\definecolor{famOR13}{HTML}{D3FCD2}
\definecolor{famOR14}{HTML}{D2FCE2}
\definecolor{famOR2}{HTML}{D2FCF4}
\definecolor{famOR3}{HTML}{D2F2FC}
\definecolor{famOR4}{HTML}{D2E0FC}
\definecolor{famOR5}{HTML}{D6D2FC}
\definecolor{famOR6}{HTML}{E8D2FC}
\definecolor{famOR7}{HTML}{FAD2FC}
\definecolor{famOR8}{HTML}{FCD2EC}
\definecolor{famOR9}{HTML}{FCD2DA}
\begin{table*}[t]
\centering
\small
\resizebox{0.8\textwidth}{!}{%
\begin{tabular}{@{}l@{\hspace{5pt}} >{\raggedright\arraybackslash}p{0.22\textwidth} >{\raggedright\arraybackslash}p{0.54\textwidth}@{}}
\toprule
Code & Nickname & Question as shown to the annotator \\
\midrule
\addlinespace[2pt]
\cellcolor{famOR1}OR1 & \cellcolor{famOR1}Cast \& props present & Tick each expected character \& prop: present AND correct entity, prop on right character. \\
\addlinespace[2pt]
\cellcolor{famOR10}OR10 & \cellcolor{famOR10}Fine details & Check each must-not-change small detail vs the sheet (correct Yes/No). Naming an unlisted change is OR10 $\cdot$ extra-changed; naming one that never appeared is OR10 $\cdot$ extra-missing. \\
\cellcolor{famOR10}OR10 $\cdot$ extra-changed-or-missing & \cellcolor{famOR10}Unlisted detail changed or missing & Derived binary. The two OR10 free-text fields, which record a listed detail that changed and an unlisted detail the annotator noticed, are merged into one yes/no: did any detail outside the listed set change or go missing? \\
\addlinespace[2pt]
\cellcolor{famOR11}OR11 & \cellcolor{famOR11}Physics \& deformation & Is body deformation/weight believable (joints, cloth lag, no rubber limbs/weightless heavy)? \\
\addlinespace[2pt]
\cellcolor{famOR12}OR12 & \cellcolor{famOR12}Pacing & Is pacing right (progresses vs dwells vs too fast)? \\
 \hline
\addlinespace[2pt]
\multicolumn{3}{@{}p{0.97\textwidth}@{}}{\textit{OR14: Per prop: does the object change on its own --- shape, colour, material, coming loose from the hand, or morphing into something else? (tick each; ignore change the STORY causes --- crumpled, torn, soaked, broken) --- PROPS only; matching the reference image is M2.2 Each option below is scored as its own binary.}} \\
\cellcolor{famOR14}OR14 $\cdot$ colour-changes & \cellcolor{famOR14} & ``Colour changes'' \\
\cellcolor{famOR14}OR14 $\cdot$ comes-loose-floats & \cellcolor{famOR14} & ``Comes loose --- floats free of the hand holding it'' \\
\cellcolor{famOR14}OR14 $\cdot$ material-changes & \cellcolor{famOR14} & ``Material changes'' \\
\cellcolor{famOR14}OR14 $\cdot$ morphs-into-else & \cellcolor{famOR14} & ``Morphs into something else'' \\
\cellcolor{famOR14}OR14 $\cdot$ shape-changes & \cellcolor{famOR14} & ``Shape changes'' \\
\addlinespace[2pt]
\cellcolor{famOR2}OR2 & \cellcolor{famOR2}Motion smoothness & How smooth/coherent is the motion (no judder/teleport/stop-start/jumps)? \\
\hline
\addlinespace[2pt]
\multicolumn{3}{@{}p{0.97\textwidth}@{}}{\textit{OR3: Across the cast: does anything about how the characters look change, break up or go missing --- colours, surfaces, shape, or a part gained/lost? (tick each kind you see --- ONE tick-set for the clip, not per character) --- CHARACTERS only, APPEARANCE only; 'same person?' is M8.1, and the NAMED must-not-change details are OR10 Each option below is scored as its own binary.}} \\
\cellcolor{famOR3}OR3 $\cdot$ colour-changes & \cellcolor{famOR3} & ``Colour changes'' \\
\cellcolor{famOR3}OR3 $\cdot$ melts-smears-loses & \cellcolor{famOR3} & ``Melts, smears or loses its shape'' \\
\cellcolor{famOR3}OR3 $\cdot$ part-missing-appears & \cellcolor{famOR3} & ``A part of them is missing, or something appears that should not be there --- a limb, a hand, hair, an accessory'' \\
\cellcolor{famOR3}OR3 $\cdot$ shape-proportions-change & \cellcolor{famOR3} & ``Shape or proportions change'' \\
\cellcolor{famOR3}OR3 $\cdot$ surface-texture-changes & \cellcolor{famOR3} & ``Surface or texture changes'' \\
\addlinespace[2pt]
\cellcolor{famOR4}OR4 & \cellcolor{famOR4}Cast count & Per character: exactly one --- not duplicated and not silently missing? (tick each cast member) \\
\addlinespace[2pt]
\cellcolor{famOR5}OR5 & \cellcolor{famOR5}Setting stability & Did the background setting change/morph into a different place? (Yes = it changed --- polarity is inverted vs every other binary) \\
\hline
\addlinespace[2pt]
\multicolumn{3}{@{}p{0.97\textwidth}@{}}{\textit{OR6: Does everything sit right in the scene --- people AND objects AND the place: positions, sizes, resting on something, nothing clipping through, materials and light behaving? (tick each thing that does not) --- PLACEMENT \& PHYSICAL PLAUSIBILITY; a character's own appearance is OR3, a prop's is OR14 Each option below is scored as its own binary.}} \\
\cellcolor{famOR6}OR6 $\cdot$ light-shadow-shadow & \cellcolor{famOR6} & ``Light or shadow wrong --- a shadow that does not match what is there, or is a solid shape'' \\
\cellcolor{famOR6}OR6 $\cdot$ materials-behave-wrongly & \cellcolor{famOR6} & ``Materials behave wrongly --- water like a solid rod, cloth like metal, hair like stiff tubes'' \\
\cellcolor{famOR6}OR6 $\cdot$ passes-through-solid & \cellcolor{famOR6} & ``Something passes through something solid'' \\
\cellcolor{famOR6}OR6 $\cdot$ positions-front-behind & \cellcolor{famOR6} & ``Positions wrong --- who is in front of / behind what'' \\
\cellcolor{famOR6}OR6 $\cdot$ resting-person-hovering & \cellcolor{famOR6} & ``Not resting on anything --- a person hovering or sunk into the ground, an object floating with nothing holding it'' \\
\cellcolor{famOR6}OR6 $\cdot$ sizes-person-object & \cellcolor{famOR6} & ``Sizes wrong --- a person or object the wrong size for what is around it'' \\
\hline
\addlinespace[2pt]
\multicolumn{3}{@{}p{0.97\textwidth}@{}}{\textit{OR7: Inside a single scene (no cut): did anything pop, swap, vanish or appear out of nowhere? (tick what it happened to) --- the BACKSTOP for whole-person and background events; a character's own appearance is OR3, a prop's is OR14 Each option below is scored as its own binary.}} \\
\cellcolor{famOR7}OR7 $\cdot$ background & \cellcolor{famOR7} & ``Part of the background or set'' \\
\cellcolor{famOR7}OR7 $\cdot$ object & \cellcolor{famOR7} & ``An object in the scene'' \\
\cellcolor{famOR7}OR7 $\cdot$ whole-person & \cellcolor{famOR7} & ``A whole person'' \\
\cellcolor{famOR7}OR7 $\cdot$ worn-or-held & \cellcolor{famOR7} & ``Something worn or held'' \\
\addlinespace[2pt]
\cellcolor{famOR8}OR8 & \cellcolor{famOR8}Cross-cut continuity & Across cuts, does continuity hold (same chars/costume/props/place, sensible time)? (no N/A option exists on the sheet --- every pilot clip is multi-shot) \\
\addlinespace[2pt]
\cellcolor{famOR9}OR9 & \cellcolor{famOR9}Action coverage & Of the key actions decomposed from the prompt, which happened? (per action) \\
\addlinespace[2pt]
\cellcolor{famOR13}OR13 & \cellcolor{famOR13}Framing \& staging & Of the key actions, which are clearly framed \& fully visible (not cut off/cramped/hidden)? (per action) \emph{Conditional on OR9: asked per key action, only for the 14,115 of 19,650 actions OR9 records as having happened. All 5,535 unasked items are actions OR9 scored as not having happened, so the OR13 mean is framing GIVEN occurrence, not framing overall.} \\
\bottomrule
\end{tabular}}
\caption{Rubric question glossary, overall-rubric axes. Every coded name used in this paper is mapped to the exact wording the annotator was shown. Codes are numbered densely within each rubric, so a gap never implies a missing question. A tick-list parent's question is shown once in italics above its options, and each option is scored as its own binary. Conditional questions state in italics what they are conditional on. Shading groups the sub-questions of one rubric and carries no other meaning.}
\label{tab:question-glossary-or}
\end{table*}

\subsection{Item-Level and Model-Level Agreement}
\paragraph{Comparing the two agreement figures.}
The $\rho_c = 0.724$ (reported in \ref{appsec:human-annotation-protocol}) and the $\rho_c = 0.693$ in Table~\ref{tab:judge-selection-main} are not the
same measurement. The first is computed over individual annotation items, centred within question;
the second is computed over $306$ (question $\times$ model) cells, each a model-level mean across
roughly $314$ clips. One is item level and the other is an aggregate, so the two should not be read
as a narrow margin between a human panel and a judge. Measured on the same unit and the same
extended subset, the annotators reach $\rho_c = 0.699$ against the judge's $0.638$ over the overall
rubric and the capability probes, so the panel stays above the judge wherever the two are computed
alike. Table~\ref{tab:judge-selection-main}'s $\rho_c$ measures model ordering rather than item
agreement, and belongs with the per-family model-level correlations, where the judge's median is
$0.829$ (in Table ~\ref{tab:family-spearman-both}).

\subsection{Reference-to-Video Generation}
No additional generation-time prompt template is used. For each sample, the
generator receives the finalized \texttt{story\_prompt} from its story card,
together with the fixed \texttt{style} instruction (``\textit{Generate a stylized 3D CGI animated-film video}'') from the same card. These
fields are passed unchanged, along with the corresponding frozen reference
sheets in story order. This input protocol is fixed across all samples, videos,
and six model arms, apart from endpoint-specific argument names and unavailable
controls.
{
\setlength{\FrameSep}{2pt}
\begin{framed}
\begin{Verbatim}[fontsize=\tiny]
args = {
  "prompt":        {style}+{story_prompt},          # both from story card
  {refs_key}:      [{ref_sheet_url}, ...],      # frozen sheets, story order
  "duration":      10,                          # seconds
  "resolution":    "720p",
  "aspect_ratio":  "16:9",
  "seed":          42,                          # where endpoint exposes one
}
\end{Verbatim}
\end{framed}
}

\subsection{AI Judge for Video Evaluation}
\label{appsec:aijudge_corpus}
The AI judge receives the same reference images and generated video clip used in human evaluation, together with a story-specific prompt instantiated from a fixed template (following the rubric defined in Tables~\ref{tab:question-glossary-m} and~\ref{tab:question-glossary-or}). Human annotators are shown the corresponding annotation form with the same grading instructions and response semantics; story-specific placeholders are instantiated from the relevant metadata for each story. The template passed to the AI judge mirrors this structure: it first defines the grading rules, then provides the generator-visible story and reference descriptions, followed by the story-specific evaluation questions expanded from the same metadata used for human annotation. The judge is instructed to score only visible evidence in the clip and return a structured JSON response with a short rationale for each item. For a given story, the instantiated prompt is identical across model outputs and does not reveal the generating model.

{
\setlength{\FrameSep}{2pt}
\begin{framed}
\begin{Verbatim}[
    fontsize=\tiny,
    breaklines=true,
    breakanywhere=true
] 
AI-JUDGE PROMPT TEMPLATE

% You are grading one short generated video clip, exactly as a trained
% human reviewer would.

% ========================
% GRADING INSTRUCTIONS
% ========================

% The clip was generated from a short written story and a set of reference
% images. Record WHAT ACTUALLY APPEARS AND HAPPENS IN THE VIDEO, not what
% the story intended.

% Do not grade visual attractiveness or polish. A visually appealing clip
% can still be incorrect, and a rough-looking clip can still satisfy the
% story.

% Judge only visible evidence:
% - Never give credit because the story says something should happen.
% - If it cannot be seen, treat it as not having happened.
% - If an unintended error is visible, count it even if the story does
%   not mention it.

% Response options:
%   Yes      = clearly true throughout the relevant evidence.
%   Partial  = only partly true, inconsistent, or visually ambiguous.
%   No       = clearly not true.

% If a question provides only Yes/No, choose only from those options.
% For checklist questions, select every applicable failure. If nothing is
% wrong, select only the designated "nothing wrong" option. Never return
% an empty checklist.

% Important distinctions:

% 1. Action occurrence vs. visibility
%    "Did it happen?" asks whether the intended event occurs.
%    "Could you see it clearly?" asks whether the event is sufficiently
%    visible and unobstructed to verify.
%    If the action did not happen, return null for its visibility field.

% 2. Within-shot glitches vs. invented content
%    Popping, vanishing, or swapping refers to an expected entity
%    flickering, disappearing, reappearing, or morphing unexpectedly
%    within a shot.
%    Invented content refers to a new action, object, or event not
%    requested by the story.

% 3. Intended state changes
%    Do not penalize an appearance or object-state change explicitly
%    required by the story.

% 4. Shot boundaries
%    A cut is a transition to a new shot. Questions about continuity
%    across cuts are distinct from within-shot stability questions.

% ========================
% STORY
% ========================

% {story_prompt}

% ========================
% REFERENCE CHARACTERS
% ========================

% The reference images are attached in the same order as below.

% {character_1}: {visible_description_1}
% {character_2}: {visible_description_2}
% ...
% {character_n}: {visible_description_n}

% ========================
% EVALUATION QUESTIONS
% ========================

% The following questions are instantiated from this story's evaluation
% metadata. Answer every item shown.

% [CAST AND ENTITY PRESENCE]
% {cast_presence_questions}

% [IDENTITY AND APPEARANCE]
% {identity_and_appearance_questions}

% [BACKGROUND AND SPATIAL CONSISTENCY]
% {spatial_questions}

% [PROP STABILITY -- if applicable]
% {prop_questions}

% [STORY ACTIONS]
% For each required action:
%   {key_action_i}
%   - did_it_happen: Yes / No
%   - could_you_see_it: Yes / Partial / No
%     Return null if did_it_happen = No.

% [TARGET CAPABILITY]
% This story probes:
%   {capability_description}

% {capability_specific_questions}

% [MOTION AND PHYSICAL BEHAVIOR]
% {motion_physics_questions}

% [WITHIN-SHOT POPPING / VANISHING / SWAPPING]
% {within_shot_questions}

% [CONTINUITY ACROSS CUTS]
% {across_cut_questions}

% [UNREQUESTED CONTENT]
% {extra_content_questions}

% ========================
% OUTPUT FORMAT
% ========================

% Return ONLY one JSON object. Do not include commentary outside the JSON.

% Every option in the instantiated question schedule is numbered.
% Return the NUMBER of the selected option rather than repeating its text.

% Provide one short rationale (maximum 25 words) for every scored entry,
% stating the visible evidence that determined the answer.

% Use the following entry formats:

% Single-choice item:
% {"block": "<id>", "item": <n>, "choice": <option_number>,
%  "rationale": "<=25 words"}

% Multi-select item:
% {"block": "<id>", "item": <n>, "choices": [<option_numbers>],
%  "rationale": "<=25 words"}

% Per-object item:
% {"block": "prop_steady", "item": <n>, "object": "<object_name>",
%  "choices": [<option_numbers>], "rationale": "<=25 words"}

% Action item:
% {"block": "actions", "item": <n>,
%  "did_it_happen": <option_number>,
%  "could_you_see_it": <option_number_or_null>,
%  "rationale": "<=25 words"}

% Free-text item:
% {"block": "<id>", "item": <n>, "text": "<text or 'none'>"}

% Wrap all entries as:

% {"answers": [ ... ]}

% Return exactly {n_items} entries, one for every instantiated evaluation
% item.
\end{Verbatim}
\end{framed}
}

\section{Supporting evidence for Main Findings}

\begin{table}[t]
  \centering
  \resizebox{0.85\linewidth}{!}{%
  \begin{tabular}{lrrl}
    \toprule
    Adjacent pair & $\Delta$ mean clip score & $p$ (Holm) & Verdict \\
    \midrule
    Seedance 2.5 $>$ MiniMax-H3 & 0.039 & 0.001 & separated \\
    MiniMax-H3 $>$ HappyHorse 1.1 & 0.017 & 0.006 & separated \\
    HappyHorse 1.1 $>$ Wan 2.7 & 0.010 & 0.163 & \textbf{not separated} \\
    Wan 2.7 $>$ Kling O3 & 0.004 & 0.391 & \textbf{not separated} \\
    Kling O3 $>$ Grok Imagine & 0.033 & 0.001 & separated \\
    \bottomrule
  \end{tabular}}
  \caption{\footnotesize The 5 adjacent comparisons that the printed leaderboard order asserts.
  Differences are in mean video-clip score over the 317 stories; $p$ is bootstrap over stories
  (4,000 resamples) with Holm correction across all 15 pairwise comparisons. 3 of 5 adjacent
  steps survive, so the leaderboard is a partial order rather than a ranking.}
  \label{apptab:leaderboard-separation}
\end{table}

\definecolor{famM1}{HTML}{FCDCD2}
\definecolor{famM2}{HTML}{FCFCD2}
\definecolor{famM3}{HTML}{DDFCD2}
\definecolor{famM4}{HTML}{D2FCE7}
\definecolor{famM5}{HTML}{D2F2FC}
\definecolor{famM6}{HTML}{D2D2FC}
\definecolor{famM7}{HTML}{F1D2FC}
\definecolor{famM8}{HTML}{FCD2E7}
\begin{table*}[t]
\centering
\small
\resizebox{\textwidth}{!}{%
\begin{tabular}{l l l r r r r r r r}
\toprule
Rubric family & Question & Nickname & $m$ & Wan 2.7 & Kling O3 & Grok Imagine & MiniMax-H3 & HappyHorse 1.1 & Seedance 2.5 \\
\midrule
\cellcolor{famM1}Hard-motion integrity & \cellcolor{famM1}M1.1 & Performs hard motion & 40 & 0.550 & 0.637 & 0.600 & 0.800 & 0.738 & \textbf{0.938} \\
\cellcolor{famM1}Hard-motion integrity & \cellcolor{famM1}M1.2 & Identity through motion & 40 & 0.988 & 0.963 & 0.875 & 0.988 & \textbf{1.000} & 0.988 \\
\cellcolor{famM1}Hard-motion integrity & \cellcolor{famM1}M1.3 & Natural deformation & 40 & 0.787 & 0.775 & 0.812 & 0.912 & 0.850 & \textbf{0.988} \\
\cellcolor{famM1}Hard-motion integrity & \cellcolor{famM1}M1.4 & Others stay separate & 40 & 1.000 & 1.000 & 0.975 & \textbf{1.000} & 1.000 & 1.000 \\
\midrule
\cellcolor{famM2}Prop binding & \cellcolor{famM2}M2.1 & Prop used in action & 41 & 1.000 & 1.000 & 1.000 & \textbf{1.000} & 1.000 & 1.000 \\
\cellcolor{famM2}Prop binding & \cellcolor{famM2}M2.2 & Prop matches reference & 41 & 0.854 & 0.890 & 0.598 & 0.878 & 0.817 & \textbf{0.939} \\
\cellcolor{famM2}Prop binding & \cellcolor{famM2}M2.3 & Prop use sensible & 41 & 0.939 & 0.951 & 0.854 & 0.963 & 0.951 & \textbf{0.976} \\
\midrule
\cellcolor{famM3}Interaction & \cellcolor{famM3}M3.1 & Did this interaction happen? & 39 & 0.470 & 0.412 & 0.443 & 0.630 & \textbf{0.724} & 0.715 \\
\cellcolor{famM3}Interaction & \cellcolor{famM3}M3.3 & Contact-rich, not idle & 39 & 0.833 & 0.744 & 0.782 & 0.872 & \textbf{0.910} & 0.872 \\
\midrule
\cellcolor{famM4}Occlusion & \cellcolor{famM4}M4.1 & Visible part correct & 40 & 0.900 & 0.863 & 0.875 & 0.900 & \textbf{0.975} & 0.963 \\
\cellcolor{famM4}Occlusion & \cellcolor{famM4}M4.2 & Same character returns & 40 & 0.912 & 0.938 & 0.938 & 0.975 & \textbf{1.000} & 1.000 \\
\cellcolor{famM4}Occlusion & \cellcolor{famM4}M4.3 & Depth correct & 40 & 0.975 & 0.988 & 0.963 & 0.963 & 0.988 & \textbf{1.000} \\
\cellcolor{famM4}Occlusion & \cellcolor{famM4}M4.4 & Bindings survive occlusion & 40 & \textbf{0.950} & 0.875 & 0.900 & 0.925 & 0.925 & 0.950 \\
\midrule
\cellcolor{famM5}Look-alike & \cellcolor{famM5}M5.1 & Both present \& active & 37 & 1.000 & 1.000 & 1.000 & \textbf{1.000} & 1.000 & 0.973 \\
\cellcolor{famM5}Look-alike & \cellcolor{famM5}M5.2 & Target does the action & 33 & 0.970 & 0.970 & \textbf{1.000} & 0.909 & 1.000 & 1.000 \\
\cellcolor{famM5}Look-alike & \cellcolor{famM5}M5.3 & Look-alike never interacts & 33 & \textbf{0.970} & 0.848 & 0.848 & 0.818 & 0.970 & 0.970 \\
\cellcolor{famM5}Look-alike & \cellcolor{famM5}M5.4 & Never swapped & 33 & 0.985 & 0.970 & 0.955 & \textbf{1.000} & 1.000 & 1.000 \\
\midrule
\cellcolor{famM6}Twin & \cellcolor{famM6}M6.1 & Both twins present \& active & 39 & \textbf{1.000} & 0.949 & 1.000 & 0.974 & 1.000 & 1.000 \\
\cellcolor{famM6}Twin & \cellcolor{famM6}M6.2 & Distinguishing detail kept & 39 & 0.910 & 0.833 & \textbf{0.987} & 0.923 & 0.910 & 0.962 \\
\cellcolor{famM6}Twin & \cellcolor{famM6}M6.3 & Correct twin acts & 35 & 0.971 & 0.800 & \textbf{1.000} & 0.857 & 0.971 & 1.000 \\
\cellcolor{famM6}Twin & \cellcolor{famM6}M6.4 & Twin never interacts & 35 & \textbf{0.971} & 0.771 & 0.943 & 0.743 & 0.971 & 0.943 \\
\cellcolor{famM6}Twin & \cellcolor{famM6}M6.5 & Exactly two (no duplicate) & 39 & 0.897 & 0.872 & 0.872 & 0.974 & 0.949 & \textbf{1.000} \\
\midrule
\cellcolor{famM7}Handover & \cellcolor{famM7}M7.1 & Contact physically real & 40 & 0.775 & 0.838 & 0.738 & \textbf{0.912} & 0.875 & 0.875 \\
\cellcolor{famM7}Handover & \cellcolor{famM7}M7.2 & Weight reads right & 40 & 0.838 & 0.800 & 0.787 & 0.838 & 0.800 & \textbf{0.912} \\
\cellcolor{famM7}Handover & \cellcolor{famM7}M7.3 & Contact clearly staged & 40 & 0.812 & 0.938 & 0.825 & \textbf{0.963} & 0.925 & 0.938 \\
\midrule
\cellcolor{famM8}End-to-end Persistence & \cellcolor{famM8}M8.1 & Identity holds first-to-last & 41 & \textbf{1.000} & 0.959 & 0.963 & 0.982 & 0.974 & 1.000 \\
\cellcolor{famM8}End-to-end Persistence & \cellcolor{famM8}M8.2 & Prop lifecycle complete & 39 & 0.863 & 0.800 & 0.855 & 0.836 & 0.931 & \textbf{0.957} \\
\bottomrule
\end{tabular}}

\caption{Per-question capability profile, probe families M1 to M8. Mean human score for every scored rubric question, by model; the best model in each row is bold. $m$ is the number of story prompts the question was asked on. The rubric family is named as the Figure~\ref{fig:fig1_radarplots} spokes label it, and a rule separates each family. A blank nickname means the question's nickname is the family name itself. Shading groups the questions of one family and carries no other meaning. Exact wording for every code is in Table~\ref{tab:question-glossary-m}.}
\label{tab:per-question-m}
\end{table*}

\definecolor{famOR1}{HTML}{E7F4FE}
\definecolor{famOR2}{HTML}{E3F2FE}
\definecolor{famOR3}{HTML}{DFF1FE}
\definecolor{famOR4}{HTML}{DBEFFE}
\definecolor{famOR5}{HTML}{D7EEFE}
\definecolor{famOR6}{HTML}{D3ECFE}
\definecolor{famOR7}{HTML}{CFEAFE}
\definecolor{famOR8}{HTML}{CCE9FE}
\definecolor{famOR9}{HTML}{C8E7FE}
\definecolor{famOR10}{HTML}{C4E5FE}
\definecolor{famOR11}{HTML}{C0E4FE}
\definecolor{famOR12}{HTML}{BCE2FE}
\definecolor{famOR13}{HTML}{B8E0FE}
\definecolor{famOR14}{HTML}{B4DFFE}
\begin{table*}[t]
\centering
\small
\resizebox{\textwidth}{!}{%
\begin{tabular}{l l l r r r r r r r}
\toprule
Rubric family & Question & Nickname & $m$ & Wan 2.7 & Kling O3 & Grok Imagine & MiniMax-H3 & HappyHorse 1.1 & Seedance 2.5 \\
\midrule
\cellcolor{famOR1}Cast \& props present & \cellcolor{famOR1}OR1 & Cast \& props present & 317 & 0.991 & 0.993 & 0.870 & 0.983 & 0.988 & \textbf{0.997} \\
\midrule
\cellcolor{famOR2}Motion smoothness & \cellcolor{famOR2}OR2 & Motion smoothness & 317 & 0.836 & 0.825 & 0.809 & 0.905 & 0.888 & \textbf{0.954} \\
\midrule
\cellcolor{famOR3}Appearance consistency & \cellcolor{famOR3}OR3 & colour-changes & 317 & 0.937 & 0.940 & 0.852 & 0.946 & 0.975 & \textbf{0.994} \\
\cellcolor{famOR3}Appearance consistency & \cellcolor{famOR3}OR3 & melts-smears-loses & 317 & 0.978 & 0.956 & 0.968 & 0.978 & 0.981 & \textbf{0.997} \\
\cellcolor{famOR3}Appearance consistency & \cellcolor{famOR3}OR3 & part-missing-appears & 317 & 0.744 & 0.713 & 0.653 & 0.804 & 0.779 & \textbf{0.811} \\
\cellcolor{famOR3}Appearance consistency & \cellcolor{famOR3}OR3 & shape-proportions-change & 317 & 0.874 & 0.871 & 0.744 & 0.937 & 0.776 & \textbf{0.953} \\
\cellcolor{famOR3}Appearance consistency & \cellcolor{famOR3}OR3 & surface-texture-changes & 317 & 0.987 & 0.991 & 0.934 & 0.994 & 0.994 & \textbf{1.000} \\
\midrule
\cellcolor{famOR4}Cast count & \cellcolor{famOR4}OR4 & Cast count & 317 & 0.974 & 0.895 & 0.945 & 0.944 & 0.978 & \textbf{0.986} \\
\midrule
\cellcolor{famOR5}Setting stability & \cellcolor{famOR5}OR5 & Setting stability & 317 & 0.984 & 0.994 & 0.984 & \textbf{0.994} & 0.987 & 0.994 \\
\midrule
\cellcolor{famOR6}Placement \& spatial sense & \cellcolor{famOR6}OR6 & light-shadow-shadow & 317 & 0.987 & 0.975 & 0.991 & 0.984 & 0.984 & \textbf{0.994} \\
\cellcolor{famOR6}Placement \& spatial sense & \cellcolor{famOR6}OR6 & materials-behave-wrongly & 317 & 0.946 & 0.950 & 0.931 & 0.956 & 0.893 & \textbf{0.978} \\
\cellcolor{famOR6}Placement \& spatial sense & \cellcolor{famOR6}OR6 & passes-through-solid & 317 & 0.744 & 0.669 & 0.659 & 0.691 & 0.562 & \textbf{0.757} \\
\cellcolor{famOR6}Placement \& spatial sense & \cellcolor{famOR6}OR6 & positions-front-behind & 317 & 0.830 & 0.839 & 0.858 & 0.877 & 0.931 & \textbf{0.965} \\
\cellcolor{famOR6}Placement \& spatial sense & \cellcolor{famOR6}OR6 & resting-person-hovering & 317 & 0.732 & 0.842 & 0.700 & 0.814 & 0.691 & \textbf{0.861} \\
\cellcolor{famOR6}Placement \& spatial sense & \cellcolor{famOR6}OR6 & sizes-person-object & 317 & 0.931 & 0.946 & 0.896 & \textbf{0.975} & 0.909 & 0.975 \\
\midrule
\cellcolor{famOR7}Within-shot stability & \cellcolor{famOR7}OR7 & background & 317 & 0.956 & 0.981 & 0.959 & \textbf{0.987} & 0.978 & 0.981 \\
\cellcolor{famOR7}Within-shot stability & \cellcolor{famOR7}OR7 & object & 317 & 0.798 & 0.748 & 0.644 & 0.760 & 0.770 & \textbf{0.931} \\
\cellcolor{famOR7}Within-shot stability & \cellcolor{famOR7}OR7 & whole-person & 317 & 0.943 & 0.871 & 0.877 & 0.946 & 0.934 & \textbf{0.959} \\
\cellcolor{famOR7}Within-shot stability & \cellcolor{famOR7}OR7 & worn-or-held & 317 & 0.779 & 0.719 & 0.659 & 0.738 & 0.574 & \textbf{0.811} \\
\midrule
\cellcolor{famOR8}Cross-cut continuity & \cellcolor{famOR8}OR8 & Cross-cut continuity & 317 & 0.809 & 0.916 & 0.877 & \textbf{0.934} & 0.880 & 0.931 \\
\midrule
\cellcolor{famOR9}Action coverage & \cellcolor{famOR9}OR9 & Action coverage & 317 & 0.665 & 0.652 & 0.663 & 0.775 & 0.806 & \textbf{0.829} \\
\midrule
\cellcolor{famOR10}Fine details & \cellcolor{famOR10}OR10 & Fine details & 317 & 0.969 & 0.970 & 0.901 & 0.969 & 0.974 & \textbf{0.975} \\
\cellcolor{famOR10}Fine details & \cellcolor{famOR10}OR10 & extra-changed-or-missing & 317 & 0.618 & 0.609 & 0.527 & 0.669 & 0.789 & \textbf{0.839} \\
\midrule
\cellcolor{famOR11}Physics \& deformation & \cellcolor{famOR11}OR11 & Physics \& deformation & 317 & 0.815 & 0.861 & 0.880 & 0.905 & 0.902 & \textbf{0.956} \\
\midrule
\cellcolor{famOR12}Pacing & \cellcolor{famOR12}OR12 & Pacing & 317 & 0.951 & 0.945 & 0.950 & 0.965 & 0.959 & \textbf{0.976} \\
\midrule
\cellcolor{famOR13}Action staging & \cellcolor{famOR13}OR13 & Action staging & 317 & 0.883 & 0.894 & 0.889 & 0.922 & 0.949 & \textbf{0.973} \\
\midrule
\cellcolor{famOR14}Prop appearance stability & \cellcolor{famOR14}OR14 & colour-changes & 133 & 0.891 & 0.940 & 0.902 & 0.917 & 0.985 & \textbf{0.992} \\
\cellcolor{famOR14}Prop appearance stability & \cellcolor{famOR14}OR14 & comes-loose-floats & 133 & 0.917 & 0.940 & 0.910 & \textbf{0.977} & 0.812 & 0.970 \\
\cellcolor{famOR14}Prop appearance stability & \cellcolor{famOR14}OR14 & material-changes & 133 & 0.895 & 0.947 & 0.891 & 0.917 & 0.985 & \textbf{0.992} \\
\cellcolor{famOR14}Prop appearance stability & \cellcolor{famOR14}OR14 & morphs-into-else & 133 & 0.977 & 0.992 & 0.966 & \textbf{1.000} & 0.992 & 1.000 \\
\cellcolor{famOR14}Prop appearance stability & \cellcolor{famOR14}OR14 & shape-changes & 133 & 0.789 & 0.857 & 0.688 & \textbf{0.895} & 0.759 & 0.880 \\
\bottomrule
\end{tabular}}
\caption{Per-question capability profile, overall-rubric axes. Mean human score for every scored rubric question, by model; the best model in each row is bold. $m$ is the number of story prompts the question was asked on. The rubric family is named as the Figure~\ref{fig:fig1_radarplots} spokes label it, and a rule separates each family. A blank nickname means the question's nickname is the family name itself. Shading groups the questions of one family and carries no other meaning. Exact wording for every code is in Table~\ref{tab:question-glossary-or}.}
\label{tab:per-question-or}
\end{table*}

\paragraph{How well is the model ordering resolved?}
The mean-score ranking gives an ordering of the six models, but not every adjacent difference is statistically resolved. We bootstrap mean clip scores over the 317 stories and apply Holm correction across all 15 pairwise comparisons. Thirteen of the 15 pairs remain significant at $\alpha=0.05$. Among the five adjacent pairs in the reported ranking, three separate reliably, while HappyHorse-1.1 vs.\ Wan-2.7 and Wan-2.7 vs.\ Kling-O3 do not (Table~\ref{apptab:leaderboard-separation}). Thus, the top two and bottom model are clearly separated from their immediate neighbors, whereas the middle of the ranking is only partially resolved: Wan-2.7 cannot be distinguished from either adjacent model on this corpus.

\begin{figure}[t]
    \centering
    \includegraphics[width=1.0\linewidth]{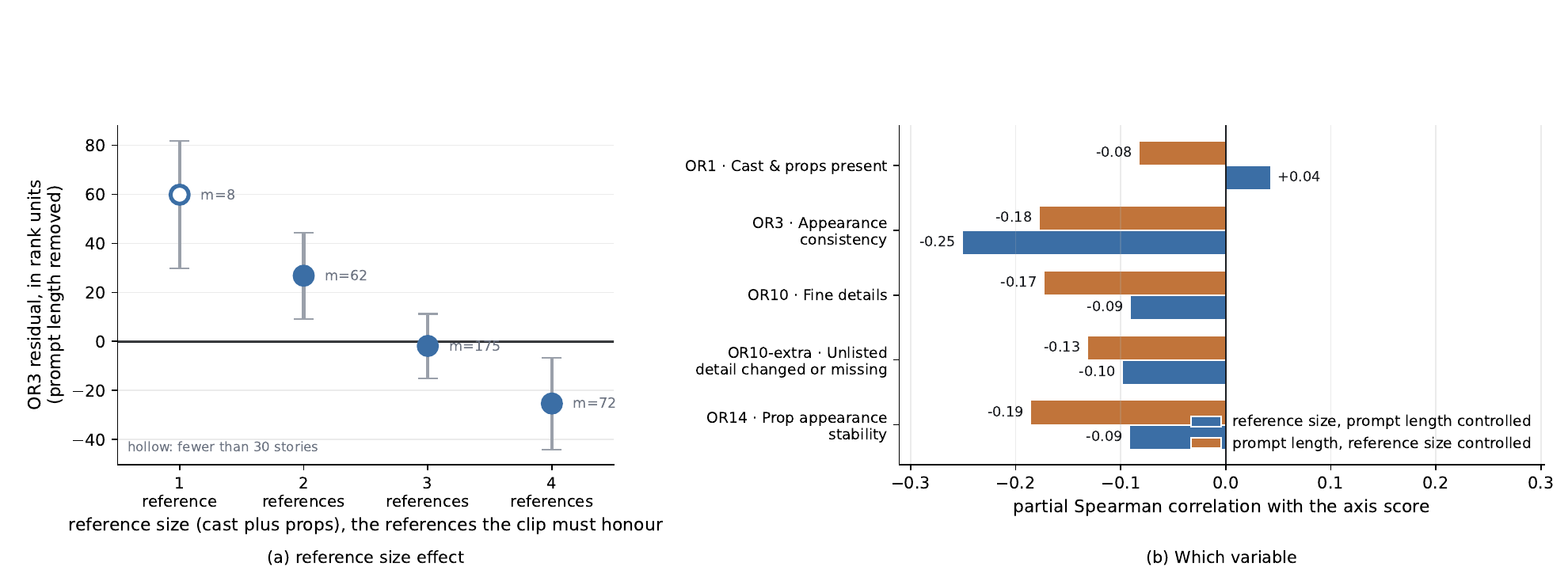}
    
\caption{\footnotesize{\textbf{Separating reference size from prompt length.}
Reference size (cast plus props) and prompt length are moderately correlated
across the 317 stories (Spearman $\rho=0.474$), appreciably more than the
$0.264$ of a characters-only definition, so residualising one out of the other
matters here. (a) Appearance consistency (OR3) by reference size after removing
the rank effect of prompt length; 0 is the corpus average at that prompt length.
Error bars show 95\% bootstrap intervals over stories, and hollow markers denote
groups with fewer than 30 stories. (b) Partial Spearman correlations $\rho$ of each
fidelity axis with reference size (blue) and prompt length (orange), each
controlling for the other. OR14 is evaluated only on stories containing props.}}
\label{figapp:refsize_fidelity}
    \label{figapp:castsize_fidelty}
\end{figure}

\paragraph{Separating reference load from prompt length.}
Reference load and prompt length co-vary, so we ask whether the reference fidelity decline in the section \ref{subsec:ref_fidelity} is explained by longer prompts rather than by the number of references itself. Figure~\ref{figapp:castsize_fidelty} separates the two effects. After removing the rank effect of prompt length, appearance consistency (OR3) still declines steadily as reference load increases (Fig.~\ref{figapp:castsize_fidelty}a); the one-reference estimate is less certain because it contains only eight stories. The partial correlations show the same pattern (Fig.~\ref{figapp:castsize_fidelty}b): OR3 retains the strongest independent association with reference load ($\rho=-0.25$), while cast and prop presence remains essentially flat ($\rho=+0.04$). In contrast, fine details, unlisted details, and prop appearance have weaker associations with reference load ($\rho=-0.09$, $-0.10$, and $-0.09$) than with prompt length ($\rho=-0.17$, $-0.13$, and $-0.19$). Thus, the drop in character appearance consistency cannot be explained by prompt length alone, whereas the other fidelity declines are more closely tied to how much the prompt specifies.

\paragraph{Presence and appearance per entity.} OR1 and OR3 are counted on different units
(Table~6): OR1 records one item per expected character and prop, whereas OR3 records one item per
clip regardless of cast size. Section~3.3 therefore reads OR3 as a per-clip score. We ask whether
its contrast holds when both axes are measured per entity. For presence, an item-level logistic
regression adjusted for props, probe mode and video model gives an odds ratio of $0.69$
($0.46$ to $1.04$) per additional character, so OR1 stays flat per entity as well. OR3 has no
per-character outcome, so we infer the per-character failure rate that would produce the observed
share of failing clips given each clip's cast size. Grouping clips by reference load as in Fig.~5,
this rate rises from $6.2\%$ to $13.1\%$, $16.3\%$ and $19.8\%$ from one reference to four, an
increase of $13.6$ points ($6.9$ to $20.2$, story-level bootstrap). The rise does not depend on the
eight one-reference stories, as it remains $6.7$ points ($2.1$ to $11.4$) from two references to
four. Most of it comes from the second character and from props rather than from a third or fourth
character (complementary log-log model; hazard ratios $3.30$, $1.58$ and $1.07$). The estimate
assumes characters fail independently; since failures cluster within a clip, it likely understates
the rise. Thus, the Section~\ref{subsec:ref_fidelity} finding holds on either unit, and no reported number changes.

\begin{figure}[t]
    \centering
    \includegraphics[width=1.0\linewidth]{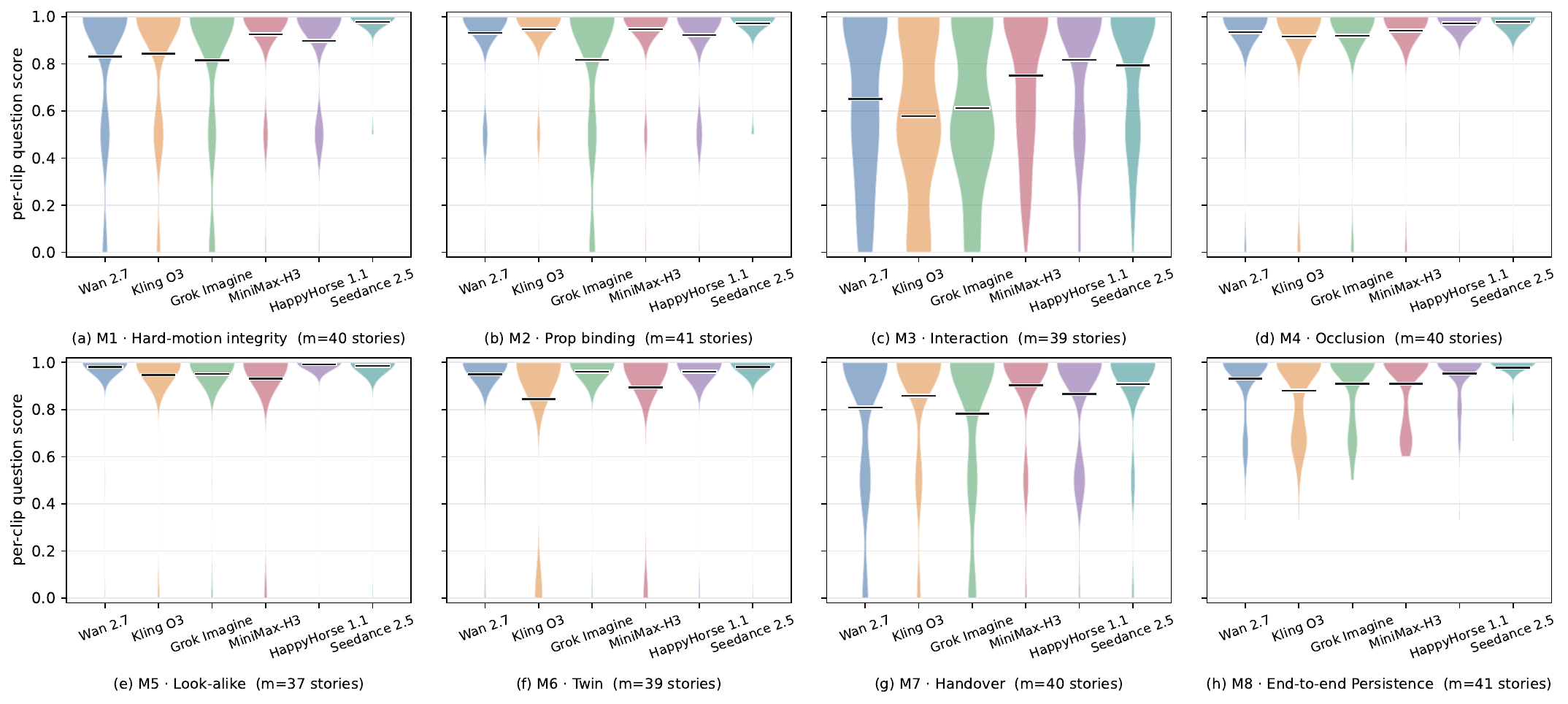}
    \caption{Per-clip score distributions for each probe family and model; ticks mark the equal-weight family means. Story counts ($m$) are shown separately in the sub-caption of each plot.}
    \label{figapp:score_distributions_profile}
\end{figure}

\begin{figure}[t]
    \centering
    \includegraphics[width=1.0\linewidth]{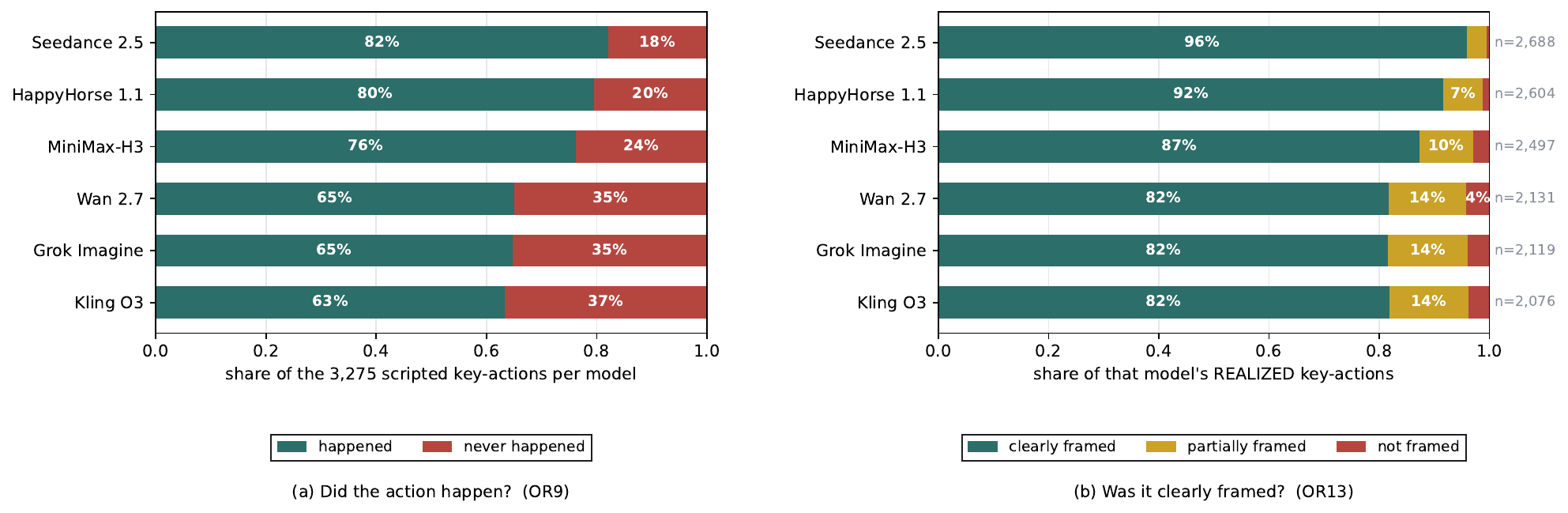}
\caption{\footnotesize{\textbf{Action coverage and staging by model.}
(a) OR9 measures the share (percentage) of scripted key actions that occur. (b) OR13 evaluates framing only for actions that occurred, classifying them as clearly staged, partially staged, or not staged; therefore, the two panels use different denominators. Bars are normalized within each model.}}
    \label{figapp:action_coverage_staging}
\end{figure}

\begin{figure*}[t]
\centering

\begin{minipage}[t]{0.54\textwidth}
    \centering
    \includegraphics[width=1\linewidth,
    trim=1.5cm 1cm 1cm 1cm,
    clip]
    {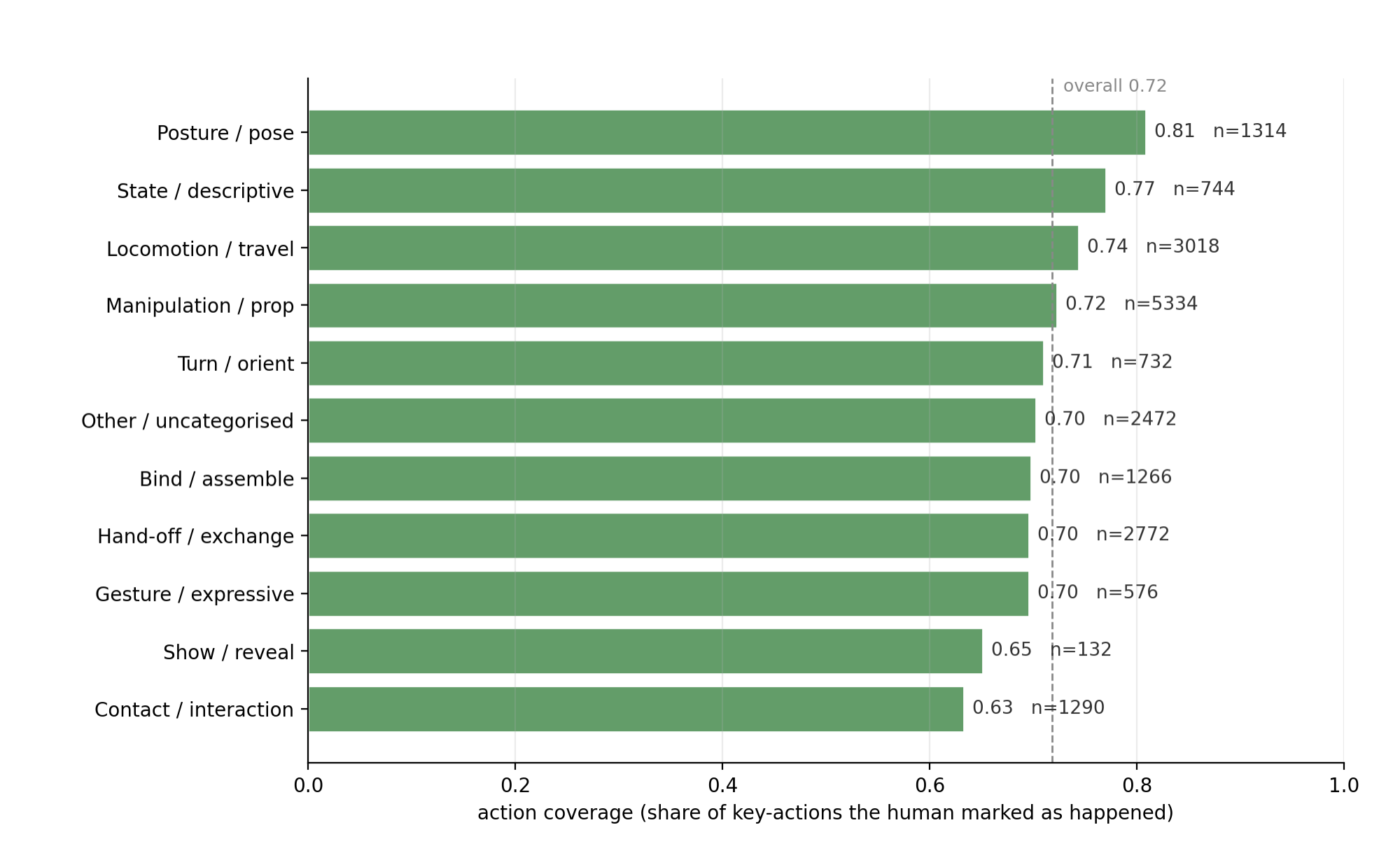}

    \captionof{figure}{
    \textbf{Action coverage by action type.}
    Here, $n$ denotes the number of scripted actions belonging to each
    action type. Contact, directly probed in M3, also has the lowest
    action coverage under OR9.
    }
    \label{figapp:action_coverage_interaction}
\end{minipage}
\hfill
\begin{minipage}[t]{0.43\textwidth}
    \centering
    \includegraphics[width=0.85\linewidth,
    trim=1.5cm 0 0 0,
    clip]
    {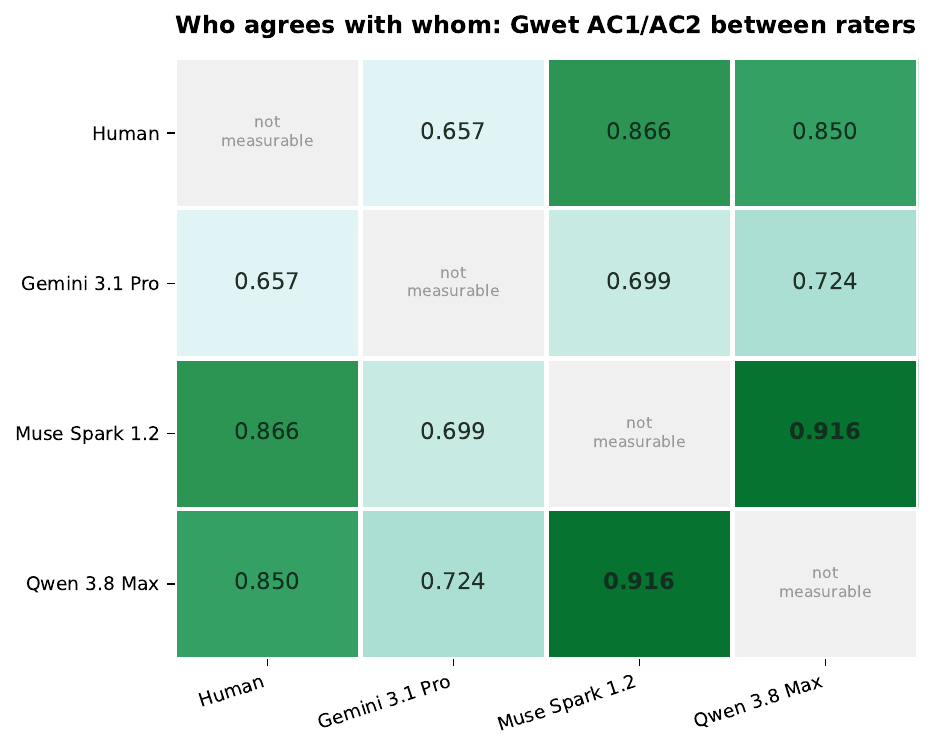}

    \captionof{figure}{
    \textbf{Pairwise judge agreement.}
    Gwet's AC1/AC2 measures how often two judges assign the same rubric
    label to the same clip, correcting for agreement expected by chance.
    Higher values indicate more consistent clip-level judgments.
    }
    \label{figapp:matrix-aijudges}
\end{minipage}

\end{figure*}

\section{Further Analysis of AI Video Judges}
\label{sec:aiJudgeSupp}

We further examine the distinction established in
Section~\ref{sec:aiJudge}: \textit{AI judges recover aggregate differences between
video-generation models substantially better than the fine-grained
clip-level judgments}, underlying those differences. Unless otherwise noted,
these analyses use the 1,876 clips from 314 stories for which both human and
AI-judge labels are available.

\subsection{The aggregate–diagnostic gap}
\label{subsec:aggregate-diagnostic-aijudge}
\paragraph{Aggregate model comparison.}
We first ask whether an AI judge reproduces the human judge-comparison ranking of the six video-generation models. Qwen~3.8~Max achieves a Spearman rank correlation of $\rho=0.886$ with human evaluations, computed over the mean scores of six models, and reproduces $78.3\%$ of question-level human model orderings (95\% CI: $0.74$--$0.82$).
Its question-centred rank correlation is $\rho_c=0.693$, and it retains
$0.87\times$ of the score separation observed under human evaluation
(Table~\ref{tab:judge-selection-full}). Among the individual judges, Qwen
therefore provides the strongest overall agreement with human relative
model comparisons. Majority-of-3 increases ordering concordance only
slightly, from $0.783$ to $0.796$, while requiring predictions from all
three judges and retaining less of the human model separation
($0.66\times$). We therefore use Qwen when an automated judge is needed for
relative model comparison.

\paragraph{Aggregation masks weak clip-level agreement.}
Preserving model rankings does not imply reproducing the clip-level
judgments from which those rankings are constructed. Table~
\ref{tab:family-spearman-both} makes this distinction explicit by computing
human--judge rank correlation at two aggregation levels. For Qwen, the
median correlation across rubric families is $0.829$ when computed over the
six model-level means, but only $0.238$ when computed over individual clips.
The gap appears across many capabilities. For example, Qwen reaches
model-level correlations of $0.943$ for Motion smoothness (OR2), Appearance
consistency (OR3), and Action coverage (OR9), while the corresponding
clip-level correlations are only $0.169$, $0.173$, and $0.499$.
Interaction (M3) similarly rises from $0.466$ over clips to $0.886$ over
model means. Aggregation therefore recovers a stable comparative signal
even when agreement on individual generations is much weaker. Consistent with this gap, the AI judges can agree more strongly with one
another than with humans: Qwen and Muse reach Gwet agreement of $0.916$,
exceeding Qwen--human ($0.850$) and Muse--human ($0.866$) agreement
(Fig.~\ref{figapp:matrix-aijudges}).

\paragraph{A reference point for the model-ranking correlation.} The correlation reported above, $\rho$=0.886 for Qwen 3.8 Max against the human ordering of the six models, is informative only against a yardstick, since the human ordering is itself estimated from a finite corpus. We therefore split the 314 stories carrying both human and judge labels into two halves at random, 400 times. Scoring the human panel on one half and comparing it against the human panel on the other gives a median Spearman correlation of 0.943 (95\% interval 0.771 to 1.000); this is the consistency with which our own annotations reproduce the model ordering on stories they did not score. Placing each judge in the same position, scored on one half and compared against the human panel on the other, gives 0.886 (0.714 to 0.943) for Qwen 3.8 Max, which matches the full-corpus estimate although it is computed on disjoint halves, 0.886 (0.657 to 0.943) for majority voting, 0.771 (0.543 to 0.943) for Gemini 3.1 Pro and 0.429 ($-$0.086 to 0.829) for Muse Spark 1.2. Qwen therefore orders the six models about as consistently as the human panel orders them across disjoint halves of the corpus. \textit{We note that this is a ceiling for the ``model ordering'' only, and says nothing about agreement on individual clips, which the preceding paragraph and Table ~\ref{tab:family-spearman-both} report.}

\paragraph{Diagnostic failures are particularly difficult.}
We further isolate the clip-level cases that depart from the dominant
outcome for a question. These minority-label items are especially relevant
for failure diagnosis because they correspond to clips on which the human
judgment differs from what would be obtained by simply predicting the
question's majority label. Qwen recovers only $12.8\%$ of these cases at
$0.300$ precision. Gemini recovers more ($33.0\%$), but at substantially
lower precision ($0.173$); Muse lies between them at $16.9\%$ recall and
$0.259$ precision. Majority voting does not resolve the problem, reaching
$17.1\%$ recall at $0.330$ precision. Thus, no evaluated judge provides
both high recall and high precision on the atypical clip-level outcomes
that matter for fine-grained diagnosis.

\paragraph{Implication for ANIMACT.} These results reveal an aggregate--diagnostic gap. AI judges
can preserve enough signal to compare video-generation models and recover many question-level
model orderings, while remaining substantially less reliable on the individual clip decisions that
explain why a model succeeds or fails. We therefore use Qwen only for relative automated model
comparison. Human annotations remain the basis for absolute ANIMACT scores, capability-level
evaluation, and fine-grained failure analysis.

\begin{figure}
    \centering
    \includegraphics[width=1.0\linewidth]{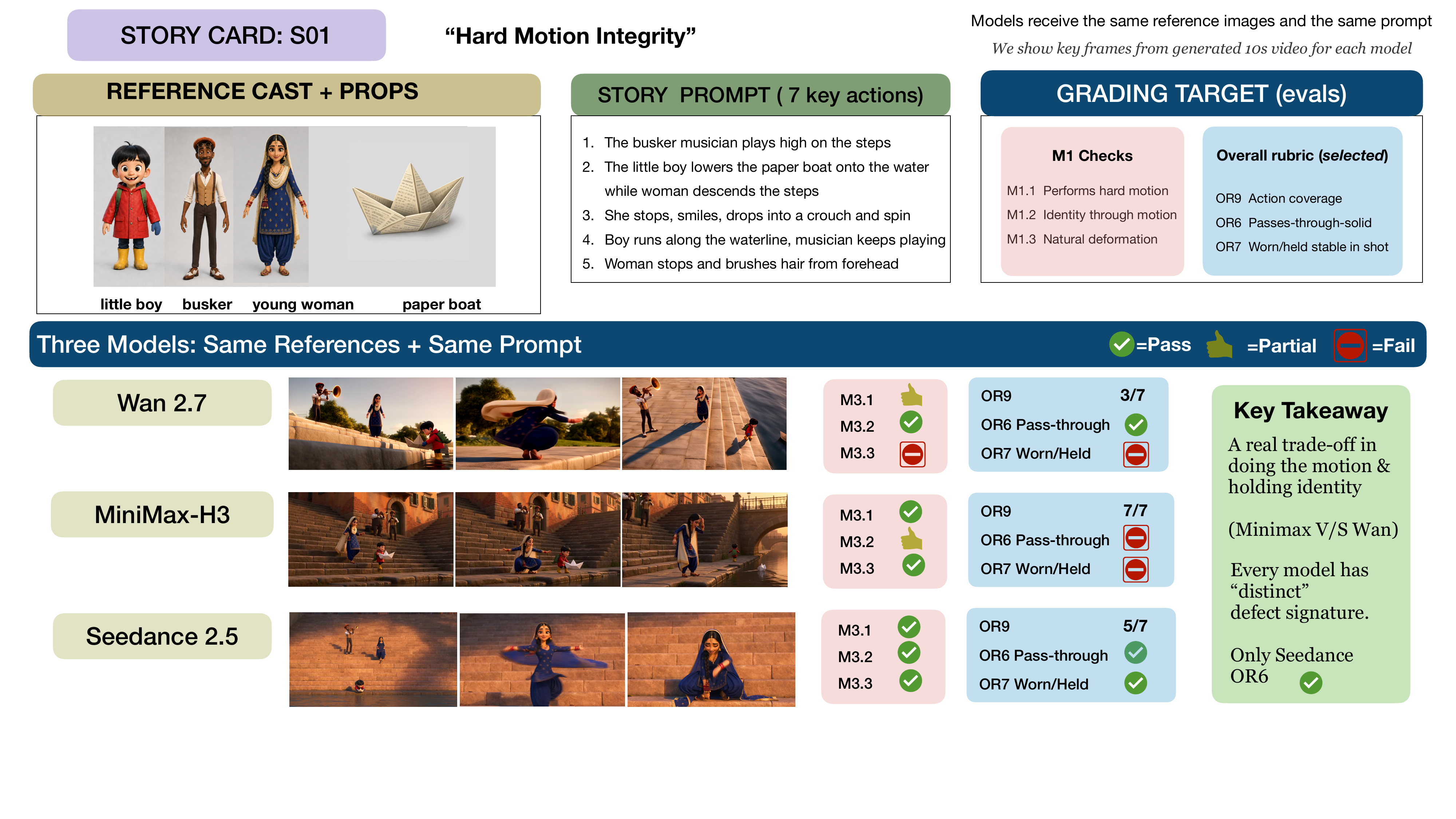}
    \caption{\small \textbf{Visual Case Study of “Hard Motion Integrity” story card. }Results shown for three models.}
    \label{fig:caseStudy}
\end{figure}

\subsection{Scaling annotation with an AI judge panel}
\label{subsec:hybrid-protocol}

\paragraph{Why a panel.} The gap above rules out replacing human annotation, but not delegating
the items where AI judges are demonstrably reliable. To find those items we need a confidence
signal that needs no model internals, and we use the agreement count: how many of three judges
(Qwen 3.8 Max, Gemini 3.1 Pro and Muse Spark 1.2) give the same answer. The panel is not a better
labeller than Qwen alone, which is marginally more accurate on the items each delegates ($98.5\%$
against $98.2\%$). A single judge, however, supplies no count, so the same rule run on Qwen alone
delegates only $7.1\%$ of items, against $31.7\%$ for the panel. The protocol has two stages run
in order: Stage~1 retires a clip unseen when the panel is confident it fails, and Stage~2
delegates individual items on the remaining clips. We describe Stage~2 first, since Stage~1
reuses its signal. Both are fitted on $67\%$ of stories and measured on the held-out third; all
figures are medians over $20$ random story splits.

\paragraph{Stage 2: delegating an item.} We group items by question, number of agreeing judges and
agreed label. A group is answered by the panel only if (i) the lower $95\%$ bound on its agreement
with the human label clears a threshold, and (ii) every rubric axis still sends at least half of
its recorded defects to a human. Condition (ii) is necessary because accuracy alone is satisfied
by always giving the modal label, which on a question answered Yes $95\%$ of the time is $95\%$
accurate yet misses every defect the benchmark exists to find.

The lower block of Table~\ref{tab:hybrid-sweep} sweeps the threshold. We adopt $0.97$, the lowest
value at which no split leaves an axis below the floor (five splits do at $0.96$, ten at $0.90$).
At $0.98$ coverage falls to $1.9\%$ and the saving turns negative, since the panel costs \$421
whether or not its answers are used. At $0.97$ the panel answers $31.7\%$ of items at $98.2\%$
accuracy, changes $0.58\%$ of final labels, and leaves $94.9\%$ of recorded defects with a human.
Fitting on our private stories and testing on the $100$ released ones gives nearly the same result
($30.7\%$ coverage, $98.5\%$ accuracy, $95.1\%$ of defects reaching a human, model-ranking
$\rho=0.943$).

\paragraph{What the panel buys.} The $98.2\%$ reflects which items are selected, not judge skill:
on accepted groups the panel always gives the usual label, so a constant predictor scores the same
there. The agreement signal's value is the selection itself. A random subset of the same size
scores $88.7\%$ and the items left with humans $84.2\%$, so the panel separates an easier third of
the corpus from a harder remainder. The protocol therefore buys throughput, not detection, and a
panel answering every item would keep only $35.4\%$ of recorded defects at $52.6\%$ precision.
The saving is concentrated: fine details and cast count carry $78\%$ of delegated items. Fine
details, where Table~\ref{tab:family-spearman-both} also shows weak clip-level agreement, is
$95.8\%$ clean, so the usual label is $98.1\%$ accurate on its delegated items yet misses $40\%$ of
its recorded defects; the per-axis floor keeps the other $60\%$ with a human. Action coverage is
the opposite case: no group clears even $0.90$, and a unanimous panel giving the usual answer is
still wrong $10.6\%$ of the time.

\paragraph{Stage 1: retiring a clip.} Stage~2 never removes a whole clip: ten axes have no
delegable group and every clip carries one, so a human still reads $37$ of $54$ items on an
average clip. A clip's verdict, however, fails as soon as any axis fails, so one trusted defect
call settles it. Stage~1 uses this. For each question we take the modal human label on the fit
stories; a clip carries a signal when all three judges depart from that label on the same
question. Reading against the modal label matters because a Yes on checklist sub-questions marks a
defect, so treating every non-Yes answer as a defect would flag $1{,}855$ of $1{,}876$ clips. A
signal is accepted when at least $20$ fit clips carry it, the lower $95\%$ bound on the chance such
a clip fails at least one axis clears a threshold, and it retires no fit clip that passes every
axis. Three signals qualify: cast count (OR4), interaction (M3.1) and end-to-end persistence
(M8.2), together firing on $180$ of $1{,}876$ clips. Action coverage and fine details fail the
last condition.

\paragraph{The retirement cap.} Retiring a clip hides all its defects, including those on the axis
that triggered it. Retiring every confident clip leaves only $36.8\%$, $47.3\%$ and $39.0\%$ of
held-out defects on the three axes reaching a human, and breaches the Stage~2 floor in all $20$
splits. We therefore retire at most half of the clips carrying each signal and keep the rest as an
audit sample. Larger shares fail: the floor is breached in $15$ splits at $0.7$ and $6$ at $0.6$.

The upper block of Table~\ref{tab:hybrid-sweep} sweeps the Stage~1 threshold with Stage~2 at
$0.97$. Coverage barely changes below $0.92$ because the cap, not the threshold, binds. We adopt
$0.90$, again the lowest value with no failing split; below it, one split leaves cast count with
$49.4\%$ of its defects reaching a human, against the $50\%$ floor. Since every accepted signal is
correct on every fit clip it covers, the threshold acts as a minimum support, about $24$ clips at
$0.90$ and $52$ at $0.95$; the three signals have $77$, $60$ and $53$.

\paragraph{Savings and costs.} At these settings $4.0\%$ of clips are closed without anyone opening
the video and $34.6\%$ of items leave the human queue, against $31.7\%$ for Stage~2 alone. This is
$219$--$329$ annotator-hours, or a net \$3{,}961--6{,}152 ($31$--$32\%$ of a human-only
\$12{,}680--19{,}020). It assumes annotation time scales with item count; since a human still opens
$96\%$ of clips, realised savings are lower. The price is defect visibility: $89.9\%$ of recorded
defects reach a human, against $94.9\%$ without Stage~1. The hidden defects sit on clips already
known to fail, so the clean-clip rate is unaffected ($6.61\%$ from hybrid labels against $6.53\%$
human, the difference coming entirely from Stage~2), but per-axis failure rates would be biased
downward, and Stage~1 should be off for such analyses. No clean clip carries an accepted signal;
with only $121$ clean clips from $84$ stories, the rule of three bounds the chance of retiring one
at $3.5\%$. All scores reported in this paper are human and use neither stage.

\begin{figure}[t]
    \centering
    \includegraphics[width=1.0\linewidth]{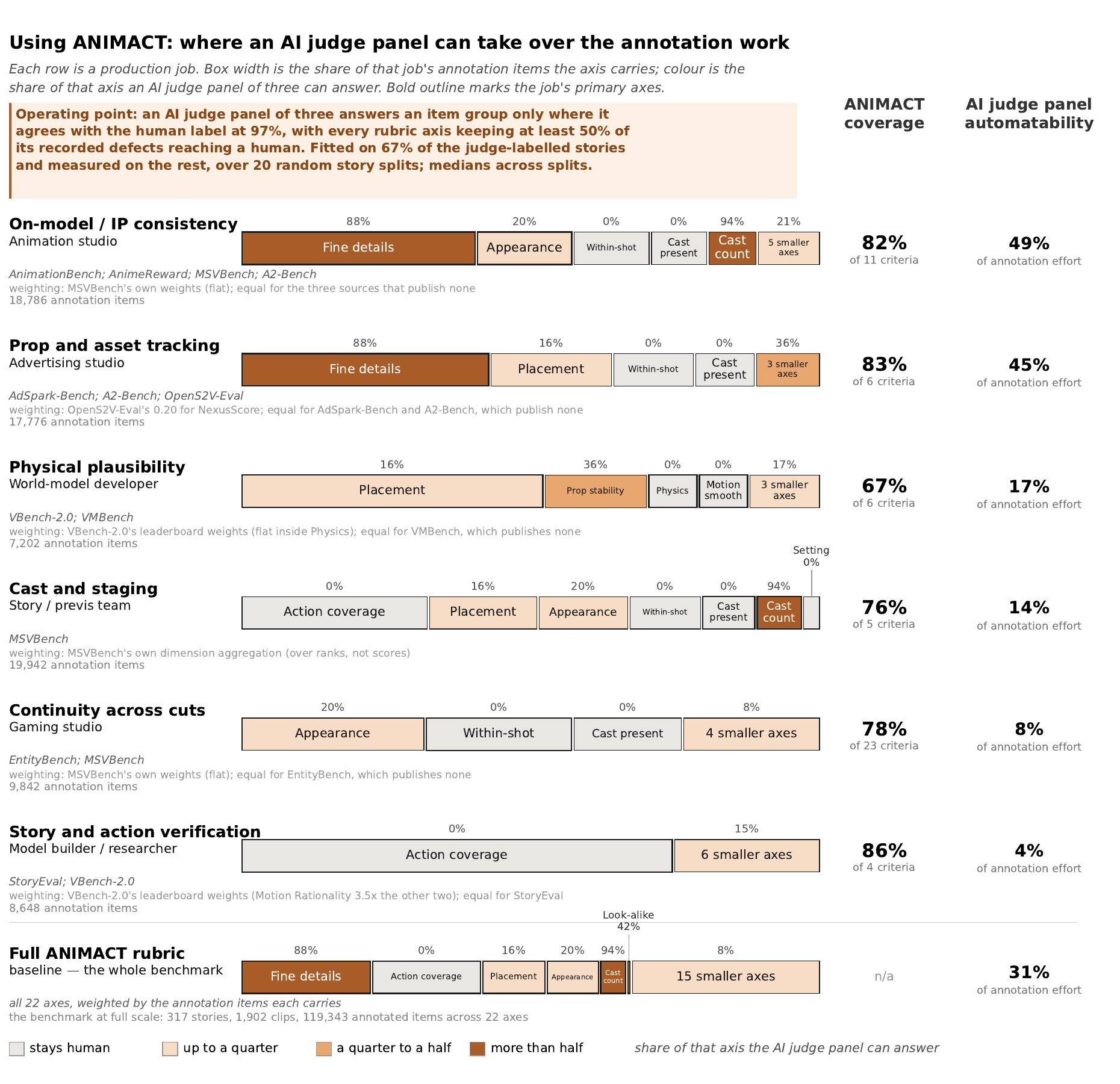}
\caption{\footnotesize\textbf{Where an AI judge panel can take over ANIMACT annotation work, by production
job.} Rows, box widths, colours and the operating point are as described in the text.
\textbf{ANIMACT coverage} is the share of a row's cited criteria for which ANIMACT asks about the
same property, weighted by each source's own published weighting where it has one and equally
otherwise; the label under each percentage says which applies. Cited sources by row: on-model and
IP consistency, AnimationBench~\citep{wu2026animationbench}, AnimeReward~\citep{zhu2025animereward},
MSVBench~\citep{shi2026msvbench} and A2-Bench~\citep{fei2025skyreels}; prop and asset tracking,
AdSpark-Bench~\citep{adspark2026}, A2-Bench and OpenS2V-Eval~\citep{yuan2026opensvnexus}; physical
plausibility, VBench-2.0~\citep{zheng2025vbench2} and VMBench~\citep{ling2025vmbench}; cast and staging,
MSVBench; continuity across cuts, EntityBench~\citep{he2026entitybench} and MSVBench; story and
action verification, StoryEval~\citep{wang2025storyeval} and VBench-2.0. Coverage asks only whether
ANIMACT puts a property in scope, not whether it measures it at the same resolution, and none of
these benchmarks evaluates the multi-reference setting ANIMACT does. The operating point is a setting rather than a constant, and
Table~\ref{tab:job-by-threshold} reports what each job gains at lower agreement thresholds.}
\label{fig:use-case-guide}
\end{figure}

\paragraph{Guidance for practitioners.} Because savings are uneven, Figure~\ref{fig:use-case-guide}
reports Stage~2 for six production jobs: the panel absorbs $49\%$ of the annotation effort for
on-model and IP consistency, $45\%$ for prop and asset tracking, $17\%$ for physical plausibility,
$14\%$ for cast and staging, $8\%$ for continuity across cuts and $4\%$ for story and action
verification, against $31\%$ for the full rubric. Jobs centred on what characters do should stay
human: action coverage, interaction and hand-over are among the ten axes with no delegable group.
Identity is mixed: counting the cast delegates at $94\%$, but confirming each character is present
\emph{and} correct delegates at none. Look-alike and twin delegate at $42\%$ and $18\%$. What
resists delegation is judging a relationship, an action or a whole clip over time, the
aggregate--diagnostic gap seen from the practitioner's side.

\paragraph{Choosing a different threshold.} The $0.97$ threshold protects every axis at once. A
practitioner scoring only part of the rubric can go lower, and Table~\ref{tab:job-by-threshold}
shows the trade per job: at $0.90$, cast and staging gains $17$ points of coverage as the share of
its defects reaching a human falls from $98\%$ to $94\%$, physical plausibility gains $31$ points
as it falls to $81\%$, and story and action verification gains almost nothing. The risk does not
show in pooled numbers: at $0.90$ no axis falls below the floor on all data, yet ten of twenty
held-out splits leave one below it. A lower threshold is therefore defensible only for axes the
practitioner also checks. Because the calibration transfers to held-out stories, practitioners can
reuse the fitted groups without labelling their own calibration sample.

\paragraph{The coverage column.} The coverage column of Figure~\ref{fig:use-case-guide} gives the
share of each job's cited criteria for which ANIMACT asks about the same property. Each cited
benchmark contributes in proportion to its share of the row's criteria, weighted internally by its
own published scheme where one exists and equally otherwise. Of the ten sources, only
VBench-2.0~\citep{zheng2025vbench2}, OpenS2V-Eval~\citep{yuan2026opensvnexus},
AnimeReward~\citep{zhu2025animereward} and MSVBench~\citep{shi2026msvbench} publish one, and only two are
not flat, each moving one row: MSVBench's higher weight on Style Consistency, the one criterion
ANIMACT does not cover, puts cast and staging at $76\%$ rather than $80\%$, and VBench-2.0's
$3.5\times$ weight on Motion Rationality raises story and action verification from $75\%$ to $86\%$.
A2-Bench~\citep{fei2025skyreels} withholds its weights and AdSpark-Bench~\citep{adspark2026}
publishes none.

Coverage means a property is in scope for both benchmarks, not that the source tests it under
multiple references, which none does, nor at the same resolution (EntityBench~\citep{he2026entitybench}
asks six cross-shot location metrics where ANIMACT asks one setting question). We count
AnimeReward's image-video consistency as covered on the reading that its conditioning image is the
character reference; otherwise that row reads $73\%$ rather than $82\%$. We cite only the criteria
relevant to each job, so an axis can look uncovered while a counterpart exists elsewhere in a
source, as with VMBench~\citep{ling2025vmbench}'s motion smoothness. Rows overlap, so weights do not sum
down the column, and pooling different instruments is our construction. EntityBench supplies $21$
of the $23$ criteria for continuity across cuts, so that row largely reflects it alone.

\begin{table*}[t]
\centering
\footnotesize
\setlength{\tabcolsep}{4pt}
\resizebox{0.95\textwidth}{!}{%
\begin{tabular}{lcccccccc}
\toprule
Judge & $\rho$ (95\% CI) & $\rho_{c}$ & Concordance (95\% CI) & Margin & Gwet & Sep. ($\times$human) & \shortstack{Minority\\recall / prec.} & Lat. (s) \\
\midrule
Gemini 3.1 Pro & 0.771 (0.54--0.94) & 0.566 & 0.738 (0.70--0.78) & $-$0.221 & 0.657 & \textbf{1.03} & \textbf{0.330} / 0.173 & 50 \\
Muse Spark 1.2 & 0.429 (-0.14--0.83) & 0.466 & 0.681 (0.63--0.73) & $-$0.015 & 0.866 & 0.45 & 0.169 / 0.259 & \textbf{20} \\
\textbf{Qwen 3.8 Max} & \textbf{0.886 (0.71--0.94)} & \textbf{0.693} & 0.783 (0.74--0.82) & $-$0.028 & 0.850 & 0.87 & 0.128 / 0.300 & 256 \\
Majority-of-3 & 0.886 (0.66--0.94) & 0.688 & \textbf{0.796} (0.76--0.83) & \textbf{$-$0.010} & \textbf{0.868} & 0.66 & 0.171 / \textbf{0.330} & -- \\
\bottomrule
\end{tabular}
}
\caption{\textbf{Judge selection.} Full version of Table \ref{tab:judge-selection-main}. All metrics are computed on the same video clips and prompt (1{,}876 clips over 314 stories with judge labels, drawn from the 317-story human panel). \textit{$\rho$} is the Spearman correlation between the human and judge orderings of the six models; $\rho_{c}$ is the question-centred rank correlation over model-ordering cells. \textit{Concordance} is the share of question-level model pairs whose human direction the judge reproduces, with a bootstrap interval over questions. \textit{Margin} is agreement minus the majority-class baseline. \textit{Separation} (Sep.) reports how much of the score spread between models is retained relative to human
annotation, where 1.0× denotes the same spread as humans. \textit{Minority recall and precision} are measured on the items where the human departs from the question's majority answer. \textit{Latency} (Lat.) is the median evaluation time per clip in
seconds. Bold marks the best value per column; for separation the best is the value closest to $1$.}
\label{tab:judge-selection-full}
\end{table*}

\begin{table}[ht]
\centering
\footnotesize
\setlength{\tabcolsep}{4pt}
\begin{tabular}{lrcccccc}
\toprule
& & \multicolumn{3}{c}{over clips} & \multicolumn{3}{c}{over the six models} \\
\cmidrule(lr){3-5}\cmidrule(lr){6-8}
Rubric family & \#clips & Gemini & Muse & Qwen & Gemini & Muse & Qwen \\
\midrule
M1 $\cdot$ Hard-motion integrity & 240 & 0.222 & 0.058 & 0.115 & 0.486 & $-$0.371 & 0.771 \\
M2 $\cdot$ Prop binding & 245 & 0.127 & 0.125 & 0.251 & 0.657 & 0.429 & 0.829 \\
M3 $\cdot$ Interaction & 216 & 0.313 & 0.394 & 0.466 & 0.771 & 0.886 & 0.886 \\
M4 $\cdot$ Occlusion & 237 & 0.124 & 0.151 & 0.063 & 0.486 & 0.600 & 0.714 \\
M5 $\cdot$ Look-alike & 222 & 0.372 & 0.600 & 0.424 & 0.600 & 0.580 & 0.429 \\
M6 $\cdot$ Twin & 233 & 0.469 & 0.484 & 0.514 & 0.714 & 0.943 & 0.829 \\
M7 $\cdot$ Handover & 239 & 0.205 & 0.151 & 0.245 & 0.943 & 0.886 & 0.943 \\
M8 $\cdot$ End-to-end Persistence & 243 & 0.348 & 0.451 & 0.336 & 0.771 & 0.429 & 0.829 \\
OR1 $\cdot$ Cast \& props present & 1,876 & 0.248 & 0.227 & 0.232 & 0.314 & 0.029 & 0.455 \\
OR2 $\cdot$ Motion smoothness & 1,876 & 0.135 & 0.077 & 0.169 & 0.886 & 0.314 & 0.943 \\
OR3 $\cdot$ Appearance consistency & 1,869 & 0.120 & 0.129 & 0.173 & 0.771 & 0.771 & 0.943 \\
OR4 $\cdot$ Cast count & 1,876 & 0.570 & 0.597 & 0.586 & 0.943 & 0.543 & 0.943 \\
OR5 $\cdot$ Setting stability & 1,876 & $-$0.012 & $-$0.006 & $-$0.002 & 0.725 & 0.034 & 0.133 \\
OR6 $\cdot$ Placement \& spatial sense & 1,875 & 0.131 & 0.060 & 0.118 & 0.943 & 0.829 & 0.886 \\
OR7 $\cdot$ Within-shot stability & 1,875 & 0.188 & 0.112 & 0.330 & 0.543 & 0.829 & 0.886 \\
OR8 $\cdot$ Cross-cut continuity & 1,873 & 0.123 & 0.084 & 0.205 & 0.714 & 0.600 & 0.886 \\
OR9 $\cdot$ Action coverage & 1,876 & 0.461 & 0.423 & 0.499 & 0.829 & 0.943 & 0.943 \\
OR10 $\cdot$ Fine details & 1,876 & 0.280 & 0.356 & 0.351 & 0.829 & $-$0.657 & 0.486 \\
OR11 $\cdot$ Physics \& deformation & 1,876 & 0.113 & 0.103 & 0.194 & 0.829 & $-$0.029 & 0.600 \\
OR12 $\cdot$ Pacing & 1,876 & 0.067 & 0.071 & 0.053 & 0.829 & $-$0.086 & 0.657 \\
\midrule
\textbf{median over families} & & \textbf{0.196} & \textbf{0.140} & \textbf{0.238} & \textbf{0.771} & \textbf{0.561} & \textbf{0.829} \\
\bottomrule
\end{tabular}
\caption{\textbf{Human versus AI-judge rank correlation by rubric family at two aggregation levels.} Left: Spearman correlation between human and judge mean clip scores across individual clips. Right: Spearman correlation computed over the six model-level mean scores within each rubric family. We use rank correlation because judge scores are systematically lower than human scores, while monotonic score shifts do not affect the ordering. 
}
\label{tab:family-spearman-both}
\end{table}

\begin{table}[t]
\centering
\small
\resizebox{\textwidth}{!}{%
\begin{tabular}{llrrrlc}
\toprule
 & & ANIMACT's & \multicolumn{4}{c}{Capability-aware prompting (50 stories)} \\
\cmidrule(lr){4-7}
Capability probed & ANIMACT questions & stories; $m$=317 & Without & With & $\Delta$ points (95\% CI) & Stories better / same / worse \\
\midrule
Actor binding & OR1, OR4 & 96.2 & 96.1 & 98.4 & \textcolor{teal}{\textbf{+2.4}} (+1.2 to +3.6) & 23 / 22 / 5 \\
Action decomposition & OR9, OR13 & 82.4 & 86.0 & 87.9 & \textcolor{teal}{+1.9} ($-$3.4 to +5.5) & 33 / 2 / 15 \\
Story's own probe & M1 to M8 & 89.3 & 90.1 & 94.6 & \textcolor{teal}{\textbf{+4.5}} (+2.1 to +7.0) & 31 / 10 / 9 \\
Appearance (indirect) & OR3, OR10 & 87.8 & 91.1 & 92.8 & \textcolor{teal}{+1.8} ($-$1.0 to +4.7) & 29 / 1 / 20 \\
\midrule
\multicolumn{7}{l}{\textit{Not targeted by any prompt rule}} \\
\rowcolor{gray!15} Motion smoothness & OR2 & 87.0 & 91.7 & 91.0 & \textcolor{purple}{$-$0.7} ($-$5.2 to +3.8) & 14 / 22 / 14 \\
\rowcolor{gray!15} Physics \& deformation & OR11 & 88.7 & 90.5 & 93.3 & \textcolor{teal}{+2.8} ($-$0.8 to +6.5) & 20 / 21 / 9 \\
\rowcolor{gray!15} Pacing & OR12 & 95.8 & 97.3 & 94.7 & \textcolor{purple}{$-$2.7} ($-$5.7 to +0.2) & 9 / 27 / 14 \\
\rowcolor{gray!15} Setting stability & OR5 & 98.9 & 98.7 & 98.3 & $-$0.3 ($-$2.7 to +1.7) & 4 / 42 / 4 \\
\rowcolor{gray!15} Placement \& spatial sense & OR6 & 86.7 & 93.1 & 92.6 & \textcolor{purple}{$-$0.6} ($-$3.1 to +1.9) & 19 / 8 / 23 \\
\rowcolor{gray!15} Within-shot stability & OR7 & 84.6 & 93.1 & 93.3 & +0.2 ($-$2.3 to +2.9) & 17 / 18 / 15 \\
\rowcolor{gray!15} Cross-cut continuity & OR8 & 89.1 & 92.8 & 95.8 & \textcolor{teal}{+3.0} ($-$0.2 to +6.2) & 16 / 29 / 5 \\
\rowcolor{gray!15} Prop appearance stability & OR14 & 91.9 & 95.5 & 94.7 & \textcolor{purple}{$-$0.8} ($-$3.3 to +2.0) & 5 / 4 / 8 \\
\midrule
\rowcolor{gray!15} \textit{Average of above untargeted} &  & 88.4 & 93.7 & 93.6 & $-$0.1 ($-$1.9 to +1.7) & 23 / 2 / 25 \\
\midrule
All questions & all of the above & 88.6 & 92.4 & 93.5 & \textcolor{teal}{+1.1} ($-$0.5 to +2.7) & 31 / 0 / 19 \\
\bottomrule
\end{tabular}
}
\caption{\textbf{ANIMACT human scores (\%) without and with capability-aware prompting, by capability}. Each clip's score is the mean of the row's questions (per-question scores as in Tables~\ref{tab:per-question-m} and~\ref{tab:per-question-or}); a row averages the clips, weighting every story equally. In the \emph{ANIMACT's stories} column, we apply the same computation to the human labels on all 317 stories; the 50 held-out test stories are somewhat easier, so the change is read between \emph{Without} and \emph{With}. The 95\% interval resamples the 50 stories (2,000 draws); \textcolor{teal}{teal} marks a gain and \textcolor{purple}{purple} a loss of at least 0.5 points, and a change is bold when its interval excludes zero. \emph{Stories}: held-out stories whose change is above / equal to / below zero (each story counted once per row); most unchanged stories score 100\% both without and with. Shaded rows are rubrics no prompt rule targets. OR14 is asked only on the 17 held-out stories with a prop.}
\label{tab:r4_capability_aware}
\end{table}

\begin{table}[t]
\centering
\small
\resizebox{1\textwidth}{!}{%
\begin{tabular}{llccccccc}
\toprule
Capability probed & ANIMACT questions & Grok Imagine & Kling O3 & MiniMax-H3 & Wan 2.7 & HappyHorse 1.1 & Seedance 2.5 & All \\
\midrule
Actor binding & OR1, OR4 & \textcolor{teal}{\textbf{+9.9}} {\scriptsize(+5.0, +15.2)} & \textcolor{teal}{+2.0} {\scriptsize($-$0.8, +5.3)} & \textcolor{teal}{+1.9} {\scriptsize($-$0.5, +4.6)} & \textcolor{purple}{$-$0.5} {\scriptsize($-$1.5, 0.0)} & \textcolor{teal}{+1.3} {\scriptsize($-$1.0, +4.8)} & \textcolor{purple}{$-$0.5} {\scriptsize($-$1.5, 0.0)} & \textcolor{teal}{\textbf{+2.4}} {\scriptsize(+1.2, +3.6)} \\
Action decomposition & OR9, OR13 & \textcolor{teal}{+3.5} {\scriptsize($-$2.4, +9.0)} & $-$0.1 {\scriptsize($-$7.2, +6.6)} & \textcolor{teal}{+4.6} {\scriptsize($-$1.8, +10.9)} & \textcolor{teal}{+3.3} {\scriptsize($-$3.2, +8.6)} & +0.3 {\scriptsize($-$5.1, +4.2)} & $-$0.3 {\scriptsize($-$6.0, +4.3)} & \textcolor{teal}{+1.9} {\scriptsize($-$3.4, +5.5)} \\
Story's own probe & M1 to M8 & \textcolor{teal}{\textbf{+8.8}} {\scriptsize(+2.8, +14.9)} & \textcolor{teal}{+4.4} {\scriptsize($-$0.7, +10.1)} & \textcolor{teal}{+3.7} {\scriptsize($-$0.2, +7.9)} & \textcolor{teal}{+3.9} {\scriptsize($-$0.3, +8.5)} & \textcolor{teal}{\textbf{+5.0}} {\scriptsize(+1.1, +8.7)} & \textcolor{teal}{+1.5} {\scriptsize($-$0.6, +3.5)} & \textcolor{teal}{\textbf{+4.5}} {\scriptsize(+2.1, +7.0)} \\
Appearance (indirect) & OR3, OR10 & \textcolor{teal}{\textbf{+7.4}} {\scriptsize(+2.1, +13.2)} & $-$0.1 {\scriptsize($-$4.1, +3.7)} & $-$0.3 {\scriptsize($-$4.5, +4.3)} & \textcolor{teal}{+1.2} {\scriptsize($-$3.0, +5.6)} & \textcolor{teal}{+3.5} {\scriptsize($-$0.6, +7.8)} & \textcolor{purple}{$-$1.0} {\scriptsize($-$3.7, +1.7)} & \textcolor{teal}{+1.8} {\scriptsize($-$1.0, +4.7)} \\
\midrule
\multicolumn{9}{l}{\textit{Not targeted by any prompt rule}} \\
\rowcolor{gray!15} Motion quality & OR2, OR11, OR12 & +0.3 {\scriptsize($-$5.3, +6.3)} & \textcolor{teal}{+1.3} {\scriptsize($-$3.3, +6.0)} & \textcolor{teal}{\textbf{+4.0}} {\scriptsize(+1.7, +6.3)} & \textcolor{purple}{$-$3.7} {\scriptsize($-$9.3, +1.7)} & \textcolor{purple}{$-$3.0} {\scriptsize($-$8.3, +2.0)} & 0.0 {\scriptsize($-$3.0, +2.7)} & $-$0.2 {\scriptsize($-$2.9, +2.5)} \\
\rowcolor{gray!15} Scene \& placement & OR5, OR6 & \textcolor{purple}{$-$1.1} {\scriptsize($-$5.7, +3.7)} & \textcolor{purple}{$-$1.4} {\scriptsize($-$4.6, +1.7)} & $-$0.3 {\scriptsize($-$3.4, +2.9)} & \textcolor{purple}{$-$3.7} {\scriptsize($-$7.7, +0.3)} & \textcolor{teal}{+2.6} {\scriptsize($-$0.6, +5.7)} & \textcolor{teal}{+0.9} {\scriptsize($-$2.0, +3.7)} & \textcolor{purple}{$-$0.5} {\scriptsize($-$2.7, +1.6)} \\
\rowcolor{gray!15} Stability \& continuity & OR7, OR8, OR14 & \textcolor{teal}{+0.5} {\scriptsize($-$4.0, +5.2)} & \textcolor{teal}{+1.8} {\scriptsize($-$2.2, +5.6)} & \textcolor{purple}{$-$1.5} {\scriptsize($-$4.2, +1.6)} & \textcolor{purple}{$-$0.6} {\scriptsize($-$4.1, +3.0)} & \textcolor{teal}{+2.3} {\scriptsize($-$2.3, +6.8)} & +0.1 {\scriptsize($-$2.7, +2.7)} & +0.4 {\scriptsize($-$1.7, +2.4)} \\
\midrule
All questions & all of the above & \textcolor{teal}{\textbf{+3.3}} {\scriptsize(+0.4, +6.4)} & \textcolor{teal}{+0.8} {\scriptsize($-$1.5, +3.1)} & \textcolor{teal}{+0.7} {\scriptsize($-$1.1, +2.9)} & \textcolor{purple}{$-$0.7} {\scriptsize($-$3.0, +1.6)} & \textcolor{teal}{+2.2} {\scriptsize($-$0.2, +4.7)} & +0.2 {\scriptsize($-$1.3, +1.7)} & \textcolor{teal}{+1.1} {\scriptsize($-$0.5, +2.7)} \\
\midrule
Decomposition, 9--12 actions (26 stories) & OR9, OR13 & \textcolor{teal}{\textbf{+9.1}} {\scriptsize(+3.7, +15.2)} & \textcolor{teal}{+4.3} {\scriptsize($-$3.0, +12.8)} & \textcolor{teal}{\textbf{+10.1}} {\scriptsize(+6.0, +14.7)} & \textcolor{teal}{\textbf{+6.5}} {\scriptsize(+1.7, +11.1)} & \textcolor{teal}{\textbf{+3.1}} {\scriptsize(+0.3, +6.2)} & \textcolor{teal}{+3.3} {\scriptsize($-$0.6, +7.2)} & \textcolor{teal}{\textbf{+6.1}} {\scriptsize(+3.7, +8.5)} \\
Decomposition, 1--5 actions (24 stories) & OR9, OR13 & \textcolor{purple}{$-$2.6} {\scriptsize($-$13.8, +5.1)} & \textcolor{purple}{$-$4.8} {\scriptsize($-$16.7, +4.2)} & \textcolor{purple}{$-$1.3} {\scriptsize($-$13.0, +10.2)} & $-$0.1 {\scriptsize($-$12.3, +9.3)} & \textcolor{purple}{$-$2.8} {\scriptsize($-$13.2, +4.1)} & \textcolor{purple}{$-$4.1} {\scriptsize($-$14.5, +4.2)} & \textcolor{purple}{$-$2.6} {\scriptsize($-$12.6, +3.8)} \\
\bottomrule
\end{tabular}
}
\caption{\textbf{Change in ANIMACT human scores (points) with capability-aware prompting, per model.} Computed as in Table~\ref{tab:r4_capability_aware} on the 50 held-out stories; \emph{All} averages the six models, as in that table. Each cell gives the change and its 95\% interval over stories (2,000 draws); \textcolor{teal}{teal} marks a gain and \textcolor{purple}{purple} a loss of at least 0.5 points, and a change is bold when its interval excludes zero. The last two rows split the stories by the number of scripted actions on their card. Shaded rows group the rubrics no prompt rule targets.}
\label{tab:r4_by_model}
\end{table}

\begin{table}[t]
\centering
\footnotesize
\setlength{\tabcolsep}{5pt}
\begin{tabular}{rlll}
\toprule
Clips & Human--human $\rho_c$ (95\% CI) & AI--human $\rho_c$ (95\% CI) & Gap (95\% CI) \\
\midrule
\multicolumn{4}{l}{\textit{Overall rubric (OR)}} \\
52 & 0.675 [0.563, 0.748] & 0.654 [0.543, 0.747] & 0.014 [-0.060, 0.133] \\
102 & 0.704 [0.645, 0.751] & 0.684 [0.619, 0.739] & 0.016 [-0.026, 0.081] \\
142 & 0.728 [0.681, 0.756] & 0.707 [0.672, 0.739] & 0.020 [-0.011, 0.045] \\
173 & 0.733 [0.695, 0.755] & 0.711 [0.689, 0.734] & 0.021 [-0.001, 0.040] \\
202 & 0.730 [0.710, 0.749] & 0.706 [0.688, 0.726] & \textbf{0.024 [0.008, 0.038]} \\
241 & 0.729 [0.721, 0.739] & 0.698 [0.689, 0.710] & \textbf{0.031 [0.025, 0.037]} \\
259 & 0.726 & 0.694 & \textbf{0.032} \\
\midrule
\multicolumn{4}{l}{\textit{Overall rubric and capability probes (OR+M)}} \\
52 & 0.656 [0.548, 0.726] & 0.638 [0.524, 0.728] & 0.011 [-0.063, 0.112] \\
102 & 0.677 [0.624, 0.728] & 0.654 [0.590, 0.705] & 0.021 [-0.024, 0.087] \\
142 & 0.696 [0.656, 0.728] & 0.668 [0.630, 0.704] & 0.029 [-0.005, 0.056] \\
173 & 0.701 [0.663, 0.725] & 0.669 [0.642, 0.696] & \textbf{0.030 [0.007, 0.056]} \\
202 & 0.699 [0.681, 0.719] & 0.658 [0.642, 0.680] & \textbf{0.041 [0.021, 0.060]} \\
241 & 0.703 [0.694, 0.717] & 0.645 [0.633, 0.658] & \textbf{0.059 [0.049, 0.066]} \\
259 & 0.699 & 0.638 & \textbf{0.062} \\
\bottomrule
\end{tabular}
\caption{\textbf{Human--human and AI--human agreement as the triple-annotated subset grows.} Item-level question-centred Spearman agreement, human--human averaged over the three rater pairs and AI--human over the same judge against each rater. At each size we draw whole stories at random, interleaved across the eight capability modes, until the sample reaches the target clip count; values are medians over 200 draws with 95\% percentile intervals. A gap whose interval excludes zero is in bold. The last row uses all 259 clips and so has no sampling variation.}
\label{tab:reliability-scaling}
\end{table}

\providecommand{\capfull}{\checkmark}
\providecommand{\caphalf}{\tikz[baseline=-0.6ex]{\draw (0,0) circle (0.6ex); \fill (0,0.6ex) arc (90:270:0.6ex) -- cycle;}}
\providecommand{\capnone}{---}
\begin{table*}[t]
\centering
\scriptsize
\setlength{\tabcolsep}{1.5pt}
\renewcommand{\arraystretch}{1.25}
\newcolumntype{L}[1]{>{\raggedright\arraybackslash}p{#1}}
\resizebox{\textwidth}{!}{%
\begin{tabular}{L{1.45cm}L{0.95cm}L{1.2cm}L{1.45cm}L{1.15cm}L{1.5cm}L{1.45cm}L{1.45cm}L{1.45cm}L{0.75cm}}
\toprule
Benchmark & Multi-\newline ref. & Animated & Ref.\newline fidelity & Action binding & Confusable identity & Occlusion recovery & Per-edge contact & Prop lifecycle & Event order \\
\midrule
T2V-\allowbreak CompBench \cite{Sun_2025_CVPR} & \capnone & \capnone & \capnone & \capfull & \capnone & \capnone & \caphalf\ Whole-prompt interaction; no touch check & \caphalf\ One state change & \capnone \\
StoryEval \cite{wang2025storyeval}& \capnone & \capnone & \capnone & \caphalf\ Same subject across events & \capnone & \capnone & \caphalf\ Event interaction; no touch check & \caphalf\ Same object across events & \capnone \\
A2-Bench \cite{fei2025skyreels}& \capfull & \capnone & \capfull & \capnone & \capnone & \caphalf\ Unnatural occlusion (user-study rating, not recovery) & \capnone & \capnone & \capnone \\
Animation\-Bench \cite{wu2026animationbench}& \capnone & \capfull & \capfull\ Canonical IP (character) description & \capnone & \capnone & \capnone & \capnone & \capnone & \capnone \\
MultiRef-Compass \cite{multiref2026}& \capfull & \caphalf\ 30\% cartoon refs & \capfull & \caphalf\ AC1 (BC) & \caphalf\ Distinguishable identities (BC) & \caphalf\ Occlusion/\allowbreak depth coherence (AQ) & \caphalf\ AC2 direction; omissions partial (BC) & \caphalf\ Attached to intended owner (BC) & \capfull \\
MSVBench \cite{shi2026msvbench}& \capfull & \caphalf\ Mixed real/\allowbreak animated & \caphalf\ Character consistency; anchor unspecified & \capfull & \capnone & \capnone & \capnone & \caphalf\ State shift/\allowbreak persistence; not prop-specific & \capnone \\
\midrule
ANIMACT & \capfull\ 1--4 refs & \capfull & \capfull\ OR10, M2.2 & \capfull\ M5.2, M6.3 & \capfull\ M5, M6 & \capfull\ M4.2, M4.4 & \capfull\ M3.1, M3.3, M7.1, M7.3 & \capfull\ M8.2 & \capnone \\
\bottomrule
\end{tabular}
}
\caption{\textbf{Capabilities scored by related benchmarks.} \protect\capfull: separately reported metric for
the column's failure. \protect\caphalf: named only inside a pooled score or a narrower metric, which the cell
names. \protect\capnone: not scored. Per-edge contact checks occurrence and direction (M3.1, M3.2) and touch
per clip (M3.3). MSVBench's Physical Interaction Accuracy scores object reactions (such as
deformation), not character contact. BC and AQ: MultiRef-Compass's Binding Correctness and
Anatomical Quality checklists. Judged from the citations.}
\label{tab:related-benchmarks}
\end{table*}

\begin{table}[t]
\centering
\footnotesize
\setlength{\tabcolsep}{3pt}
\begin{tabular}{lccccc}
\toprule
 & Clips no & Items & Splits where & & Defects still \\
 & human & answered & an axis kept & & reaching \\
Threshold & opens & by the panel & ${<}50\%$ of defects & Net saving & a human \\
\midrule
\multicolumn{6}{l}{\textit{Stage 1 swept, Stage 2 at $0.97$}} \\
$0.70$ & $25/628 = 4.0\%$ & $34.8\%$ & $1/20$ & \$3{,}989--6{,}194 & $89.7\%$ \\
$0.80$ & $25/628 = 4.0\%$ & $34.8\%$ & $1/20$ & \$3{,}989--6{,}194 & $89.7\%$ \\
$\mathbf{0.90}$ & $\mathbf{25/628 = 4.0\%}$ & $\mathbf{34.6\%}$ & $\mathbf{0/20}$ & \textbf{\$3{,}961--6{,}152} & $\mathbf{89.9\%}$ \\
$0.92$ & $20/628 = 3.3\%$ & $34.3\%$ & $0/20$ & \$3{,}930--6{,}106 & $90.4\%$ \\
$0.94$ & $9/628 = 1.4\%$ & $32.5\%$ & $0/20$ & \$3{,}705--5{,}768 & $92.3\%$ \\
$0.96$ & $0/628 = 0.0\%$ & $31.7\%$ & $0/20$ & \$3{,}597--5{,}606 & $94.9\%$ \\
$0.98$ \textit{(off)} & $0/628 = 0.0\%$ & $31.7\%$ & $0/20$ & \$3{,}594--5{,}602 & $94.9\%$ \\
\midrule
\multicolumn{6}{l}{\textit{Stage 2 swept, Stage 1 off}} \\
$0.90$ & $0$ & $47.8\%$ & $10/20$ & \$5{,}643--8{,}675 & $88.8\%$ \\
$0.95$ & $0$ & $36.6\%$ & $6/20$ & \$4{,}213--6{,}530 & $93.9\%$ \\
$0.96$ & $0$ & $35.5\%$ & $5/20$ & \$4{,}078--6{,}328 & $94.1\%$ \\
$\mathbf{0.97}$ & $0$ & $\mathbf{31.7\%}$ & $\mathbf{0/20}$ & \textbf{\$3{,}594--5{,}602} & $\mathbf{94.9\%}$ \\
$0.98$ & $0$ & $1.9\%$ & $0/20$ & net loss \$63--183 & $99.9\%$ \\
\bottomrule
\end{tabular}
\caption{\textbf{The two-stage AI-Human hybrid protocol, one stage swept at a time.} Medians over $20$
held-out story splits ($628$ clips each). Upper block: Stage~2 at $0.97$, at most half of each
signal's clips retired. Lower block: Stage~1 off. Bold rows are the adopted settings. Net saving is
annotator time at \$20/hour over $1{,}902$ clips less \$421 judge spend, against a human-only
\$12{,}680--19{,}020. In the upper block below $0.90$, one split leaves cast count at $0.494$
recall against the $0.50$ floor; we take the conservative side.}
\label{tab:hybrid-sweep}
\label{tab:clip-stage}
\label{tab:target-sweep-appendix}
\end{table}

\definecolor{capblue}{HTML}{EFF5FC}
\definecolor{controlgray}{HTML}{F3F4F6}
\definecolor{bestgreen}{HTML}{D9F2DF}

\begin{table*}[t]
\centering
\footnotesize
\setlength{\tabcolsep}{3pt}
\begin{tabular}{>{\raggedright\arraybackslash}p{1.4cm}
                >{\raggedright\arraybackslash}p{2.4cm}
                r
                >{\raggedright\arraybackslash}p{4.5cm}
                ccc}
\toprule
 & & \multicolumn{1}{c}{\shortstack{ANIMACT\\human failures}}
& & & \multicolumn{2}{c}{\shortstack{ANIMACT\\balanced accuracy}} \\
\cmidrule(lr){6-7}
Capability & ANIMACT question & / clips
& MRC metric $\cdot$ item & MRC & Same & Qwen \\
\midrule

\rowcolor{capblue}
Reference fidelity & OR10 Fine details & 157 / 600
& Detail Preservation $\cdot$ H1 (hair, headwear, scars, badges, body structure)
& 0.51 & 0.66 & \cellcolor{bestgreen}\textbf{0.71} \\

\rowcolor{capblue}
& & &
Detail Preservation $\cdot$ H3 (local details: patterns, logos, jewelry, handheld items)
& 0.56 & & \\

\addlinespace
\rowcolor{capblue}
Reference fidelity & M2.2 Prop matches reference & 21 / 90
& Detail Preservation $\cdot$ O1 (shape, silhouette)
& 0.48 & 0.57 & \cellcolor{bestgreen}\textbf{0.68} \\

\rowcolor{capblue}
& & &
Detail Preservation $\cdot$ O2 (colors, materials, textures)
& 0.49 & & \\

\rowcolor{capblue}
& & &
Detail Preservation $\cdot$ O3 (distinctive details)
& 0.49 & & \\

\addlinespace
\rowcolor{capblue}
Action binding & M5.2, M6.3 & 3 / 78
& Binding Correctness $\cdot$ AC1
(actions attributed to the intended subject)
& \textbf{0.95}$^{+}$ & 0.66 & 0.83 \\

\addlinespace
\rowcolor{capblue}
Confusable identity & M5.4 Never swapped, M6.2 Distinguishing detail kept
& 4 / 102
& Binding Correctness $\cdot$ I3
(each subject clearly distinguished)
& 0.62$^{+}$ & 0.66 & \textbf{0.73} \\

\addlinespace
\rowcolor{capblue}
Per-edge contact & M3.1 & 52 / 78
& Binding Correctness $\cdot$ AC2
(directed interactions, ``A gives to B'')
& 0.66 & 0.50 & \cellcolor{bestgreen}\textbf{0.67} \\

\midrule

\rowcolor{controlgray}
Control & OR9 Action coverage & 414 / 600
& Visual Task Following
& 0.59 & 0.75 & \cellcolor{bestgreen}\textbf{0.78} \\

\rowcolor{controlgray}
Control & OR11 Physics \& deformation & 90 / 600
& Anatomical Quality $\cdot$ dimension 1,
Biological / Structural Consistency
& 0.60 & 0.56 & \cellcolor{bestgreen}\textbf{0.69} \\

\rowcolor{controlgray}
Control & OR3 Shape or proportions change & 53 / 600
& Anatomical Quality $\cdot$ dimension 1
& \cellcolor{bestgreen}\textbf{0.61} & 0.55 & 0.52 \\

\rowcolor{controlgray}
Control & OR6/OR7 attachment items & 261 / 600
& Anatomical Quality $\cdot$ dimension 3,
Physical Attachment \& Spatial Plausibility
& \cellcolor{bestgreen}\textbf{0.65} & 0.60 & 0.60 \\

\bottomrule
\end{tabular}

\caption{\textbf{MultiRef-Compass \cite{multiref2026} (MRC)
items vs ANIMACT questions on the same $600$ public clips},
scored against ANIMACT's human labels ($0.5$ = chance).
\textbf{MRC}: item AUC with MRC's own Gemini judge, which MRC assigns
per metric: Gemini 3.5 Flash for Detail Preservation and
Binding Correctness, Gemini 3.1 Pro for Visual Task Following
and Anatomical Quality.
\textbf{ANIMACT}: balanced accuracy of the same Gemini judge as the
row's MRC metric, so only the questions differ, and of
Qwen 3.8 Max, ANIMACT's judge.
Only pairs scoring the same failure are shown; occlusion
recovery and prop lifecycle are omitted because MRC's
closest items score occlusion plausibility and prop ownership.
Multi-question rows count a clip as failed if any question failed.
\textbf{$^{+}$ symbol}: with fewer than $10$ human failures, the MRC AUC rests on
how MRC scored a handful of clips, so it supports only a rough reading.
Light blue denotes matched capability rows, gray denotes
control rows, and green highlights the highest reported
score in each row.}

\label{tab:mrc-vs-animact}
\end{table*}

\begin{table}[t]
\centering
\footnotesize
\setlength{\tabcolsep}{3pt}
\begin{tabular}{lccccl}
\toprule
 & \multicolumn{4}{c}{\textbf{Items answered by the panel /}} & \\
 & \multicolumn{4}{c}{\textbf{defects still reaching a human,}} & \\
 & \multicolumn{4}{c}{\textit{by Stage~2 agreement threshold}} & \\
\cmidrule(lr){2-5}
\textbf{Production job} & \textbf{0.90} & \textbf{0.93} & \textbf{0.95} & \textbf{0.97} & \textbf{Axis that binds} \\
\midrule
On-model / IP consistency & 66\% / .78 & 63\% / .80 & 55\% / .85 & \textbf{49\% / .87} & Fine details \\
Prop and asset tracking & 63\% / .80 & 56\% / .84 & 49\% / .89 & \textbf{45\% / .90} & Fine details \\
Cast and staging & 31\% / .94 & 28\% / .95 & 19\% / .98 & \textbf{14\% / .98} & Cast count \\
Continuity across cuts & 38\% / .86 & 36\% / .87 & 23\% / .94 & \textbf{8\% / .98} & Appearance \\
Physical plausibility & 48\% / .81 & 28\% / .91 & 18\% / .98 & \textbf{17\% / .98} & Prop stability \\
Story and action verification & 10\% / .99 & 7\% / 1.00 & 6\% / 1.00 & \textbf{4\% / 1.00} & Persistence \\
Full ANIMACT rubric & 48\% / .89 & 43\% / .91 & 36\% / .94 & \textbf{31\% / .95} & Fine details \\
\bottomrule
\end{tabular}
\caption{\textbf{What each production job gains and gives up as the threshold moves.} Stage~2
only, as in Figure~\ref{fig:use-case-guide}. Lowering the threshold lets the panel answer more
items but lets more defects pass unseen. We adopt $0.97$ (bold), the only setting with no split
leaving an axis below the $50\%$ floor. \textbf{Axis that binds}: the job's axis with the smallest
share of defects reaching a human at $0.97$ (min.\ $20$ defects), so the first to lose defects if
the threshold is lowered.}
\label{tab:job-by-threshold}
\end{table}

\section{Limitations and Future Scope}
\label{appsec:limitations}
ANIMACT keeps generation settings as consistent across models as their public
interfaces allow, although endpoint capabilities are not identical. In
particular, Kling~O3 and Grok~Imagine do not expose a user-specified seed in
the configurations used here. Because we generate one clip per story--model
pair, our results characterize performance under a standardized single
generation rather than the full output distribution of each model. Repeated
generations would enable estimation of per-model failure probabilities, but
would substantially increase both generation and human-evaluation cost. Our
evaluation also focuses on approximately 10\,s clips, a common visual domain,
a fixed aspect ratio, and no required spoken dialogue. We chose 10\,s because
shorter settings often leave insufficient time to realize three ordered story
beats and their interactions. Extending the evaluation to shorter and longer
durations, dialogue-bearing content, and longer multi-shot narratives would
broaden the operating regimes covered by the benchmark.

ANIMACT's controlled asset construction enables systematic coverage of
difficult cases such as look-alike casts, identity confusions, handovers, and
rare interactions that are difficult to curate at scale. At the same time,
parts of the corpus are model-assisted: reference images are generated with an
image-generation model and story-card text is generated from author-specified
constraints. Although all generated assets are manually verified before use,
some visual, representational, or linguistic regularities of these models may
remain in the benchmark distribution. Future work can broaden the asset pool
with independently sourced, artist-created, multi-model-generated, or
appropriately licensed production characters and environments, while retaining
the same controlled capability design.

A small number of criteria retain some annotation subjectivity despite the
structured rubric. Shot continuity is one example: annotators currently infer
shot boundaries from the generated video and then judge whether characters,
props, and surroundings remain consistent across the transition. Providing
verified shot boundaries, or localizing failures directly to frames,
intervals, contacts, or state transitions, could further reduce annotation
noise. More generally, automated evaluation may benefit from specialized
verifiers for identity, action completion, contact events, state changes, and
continuity rather than relying on a single general-purpose VLM judge.

Beyond evaluation, ANIMACT provides a structured basis for improving
multi-reference video generation. Richer beat-level or hierarchical
conditioning may improve temporal execution, but because current systems differ
in whether they natively support such inputs, this setting should be evaluated
separately from the matched-prompt comparison used here. The same taxonomy
extends naturally to multi-shot generation by evaluating identity, action,
interaction, and state consistency both within and across shot boundaries.
A complementary direction is to train a model-agnostic prompt rewriter that
translates the same story into generation-ready instructions emphasizing
temporal decomposition, actor--action binding, interaction, and persistence.
Finally, ANIMACT's structured failure annotations can support targeted SFT,
preference optimization, rejection sampling, and reinforcement learning with
capability-specific verifiable rewards on trainable public models, using clean
synthetic examples and specialized verifiers to connect diagnosis directly to
model improvement.

\section{Baseline Comparisons}

\subsection{Capability-aware prompting guided by ANIMACT}
\label{sec:capabilty-aware}
\paragraph{Setup.} We ask whether ANIMACT's diagnostics can be turned into prompt guidance that improves the
capabilities they diagnose. We wrote two rules from failures ANIMACT exposes. \textit{Actor binding} introduces each
reference image with visible features and then names each character by the same feature at every mention.
\textit{Action decomposition} gives each scripted action its own sentence in a timed window and states who acts on
whom and the visible result. Each story also receives the rule for its own probe (M1 to M8). The rule wording was
written and tuned on development stories only. We then rewrote one prompt per story, shared by all six models with
the same reference images, endpoints and settings, for 50 held-out stories, and human annotators rated the 300 new
clips on the same ANIMACT questions. We compare these clips with the original ANIMACT human scores of the same 300
story-model pairs, so story difficulty is held fixed and only the prompt changes.

\paragraph{By capability.} Table~\ref{tab:r4_capability_aware} reports the ANIMACT human scores without and with
capability-aware prompting. The held-out stories are easier than the benchmark as a whole (92.4\% against 88.6\% over
all questions), so we read the change between \textit{Without} and \textit{With}. The two capabilities with a
dedicated rule improve: \textit{actor binding} rises 2.4 points (+1.2 to +3.6) and the \textit{story's own probe}
4.5 points (+2.1 to +7.0), with 23 and 31 of the 50 stories better and 5 and 9 worse. \textit{Action
decomposition} rises 1.9 points, but its interval crosses zero ($-$3.4 to +5.5). In contrast, the eight rubrics that
no rule targets do not move on average ($-$0.1, $-$1.9 to +1.7), and none of them changes significantly; the
largest shifts are cross-cut continuity (+3.0, $-$0.2 to +6.2) and pacing ($-$2.7, $-$5.7 to +0.2). This suggests
that the gain follows the diagnosed capabilities rather than a general effect of a longer, more detailed prompt.
The downward trend in pacing is plausibly the cost of fitting every action into a timed window. Averaged over all
questions, the gain is diluted to 1.1 points ($-$0.5 to +2.7).

\paragraph{By model.} Table~\ref{tab:r4_by_model} breaks the same changes down by model. The gains are largest
where ANIMACT found the most weakness. Grok Imagine, the model with the lowest cast-and-props score in
Table~\ref{tab:per-question-or} (87.0\%), gains the most: \textit{actor binding} +9.9 points (+5.0 to +15.2), its
\textit{story's own probe} +8.8 and appearance +7.4, all with intervals above zero, and +3.3 over all questions
(+0.4 to +6.4). HappyHorse 1.1 gains 5.0 points on its own probe (+1.1 to +8.7). Seedance 2.5, the strongest model
on cast and props, barely moves: no change exceeds 1.5 points in either direction and none is significant. Among
the untargeted rubrics, the only significant change in any model is a gain, motion quality for MiniMax-H3 (+4.0,
+1.7 to +6.3). Wan 2.7 loses 3.7 points on both motion quality and scene \& placement, but neither interval
excludes zero. This indicates that ANIMACT's per-model profile also points to where such guidance is likely to pay
off.

\paragraph{Decomposition and story length.} The last two rows of Table~\ref{tab:r4_by_model} split the stories by
the number of scripted actions on their card. On the 26 stories with 9--12 actions, \textit{action decomposition}
rises 6.1 points (+3.7 to +8.5); the change is positive for all six models and its interval excludes zero for four
(Grok Imagine +9.1, MiniMax-H3 +10.1, Wan 2.7 +6.5, HappyHorse 1.1 +3.1). On the 24 stories with 1--5 actions it
shows no gain ($-$2.6, $-$12.6 to +3.8), and no model's change there is significant. One possible reason is that a
short script leaves little for a timed decomposition to organise. We note that this split was made after seeing the results and that it coincides with story type: all 24
short stories are single-capability stories, so the length effect cannot be separated from the story family.

\subsection{Comparison with MultiRef-Compass}
\label{subsec:mrc-comparison}

\paragraph{What the two benchmarks score.} MultiRef-Compass (MRC)~\citep{multiref2026} is
the closest published benchmark to ANIMACT: it conditions on multiple references, $30\%$ of them
cartoon, and scores entity fidelity, detail preservation, binding, visual task following and event
order. It is an audio-video benchmark, and its lip-sync, speech and sound metrics fall outside
ANIMACT's video-only scope, so we compare only its silent-video metrics. The items relevant to
ANIMACT's capability probes (I3, AC1, AC2, the attachment item and the occlusion item;
Table~\ref{tab:related-benchmarks}) are single entries inside a $1$--$5$ checklist score for
Binding Correctness or Anatomical Quality. ANIMACT instead asks each failure as its own question:
does each scripted contact happen (M3.1), does the target rather than the look-alike or twin act
(M5.2, M6.3), does the same character return after occlusion (M4.2), and does the prop complete
its arc (M8.2). MRC scores event order, which ANIMACT does not; ANIMACT scores each action's
occurrence and staging (OR9, OR13).

\paragraph{Setup.} To compare the two on the same clips rather than by rubric definitions, we ran
MRC's released toolkit with its own Gemini judges at its proposed
settings ($4$ fps, temperature $0$) on the $600$ clips of our $100$ public stories ($6$ video
models), giving it the same video files, reference images and prompt the video model received.
For each capability of Table~\ref{tab:related-benchmarks} we paired the MRC item that targets the
same failure with the corresponding ANIMACT question, and scored both against the ANIMACT human
labels of the same clips: AUC for the MRC item score, and balanced accuracy for a judge answering
the ANIMACT question. We answer the ANIMACT question first with the Gemini model MRC assigns to
that metric (Gemini 3.5 Flash for Detail Preservation and Binding Correctness, Gemini 3.1 Pro for
Visual Task Following and Anatomical Quality), so only the questions differ, and then with
Qwen 3.8 Max, the judge ANIMACT uses. The pairing was fixed before any score was read.
Table~\ref{tab:mrc-vs-animact} reports the result.

\paragraph{With the judge held fixed, ANIMACT's questions separate failures that MRC's items
miss.} Table~\ref{tab:mrc-vs-animact} shows MRC's items near chance on referenced detail: on fine
details (OR10), the Detail Preservation items reach $0.51$ to $0.56$ against $0.66$ for the same
judge answering the ANIMACT question, on prop fidelity (M2.2) $0.48$ to $0.49$ against $0.57$,
and on action coverage (OR9) Visual Task Following reaches $0.59$ against $0.75$. With
Qwen 3.8 Max these rise to $0.71$, $0.68$ and $0.78$. Per-edge contact behaves differently: MRC's
AC2 item reaches $0.66$, which the same Gemini judge does not match on M3.1 ($0.50$) and Qwen
matches ($0.67$). MRC is ahead on shape changes (OR3, $0.61$ against $0.55$ and $0.52$) and on
attachment defects (OR6/OR7, $0.65$ against $0.60$). Action binding and confusable identity cannot
be compared: they rest on only $3$ and $4$ human failures, so each score turns on a handful of
clips and supports only a rough reading (marked $^{+}$ in Table~\ref{tab:mrc-vs-animact}).

\paragraph{What this suggests.} ANIMACT adds most where a failure concerns specific referenced
details or whether each scripted action occurs. For interaction, the choice of judge matters as
much as the question, and MRC's anatomy metrics remain complementary to ANIMACT's rubric. Mapping
ANIMACT's questions onto the metrics of the six benchmarks in
Table~\ref{tab:related-benchmarks} points the same way: $74.8\%$ of failing clips contain at
least one failure that none of them scores as its own quantity, and no single benchmark targets
more than $52.0\%$ of the $10{,}203$ failed items.

\paragraph{Limitations.} Running the released toolkit on data outside its own benchmark required
changes, which our repository records in full; three can affect a score. Visual task following is
scored as the unweighted mean of its item verdicts, because the toolkit weights items through a
table covering only its own $1{,}518$ benchmark questions. The rejudge pass is not applied, as
the released code does not contain it, so all MRC scores are single-pass. The Gemini 3.5 Flash
alias is answered by whichever model Google serves under it, which we record per call. The pairs
are also small where ANIMACT's probes are narrow: action binding rests on $3$ human failures in
$78$ clips and confusable identity on $4$ in $102$, so those two rows should be read as
indicative. Occlusion recovery and prop lifecycle are not compared, because MRC's closest items
score occlusion plausibility and prop ownership rather than recovery and the prop's arc.

\end{document}